\documentclass{article}

    \PassOptionsToPackage{numbers, compress}{natbib}

\usepackage[main, final]{neurips_2026}
\usepackage{atbegshi}
\AtBeginShipoutNext{\global\textfloatsep=20pt plus 2pt minus 4pt}

\usepackage[utf8]{inputenc} 
\usepackage[T1]{fontenc}    
\usepackage{hyperref}       
\usepackage{url}            
\usepackage{booktabs}       
\usepackage{amsfonts}       
\usepackage{nicefrac}       
\usepackage{microtype}      
\usepackage{xcolor}         
\usepackage{amsmath}
\usepackage{graphicx} 
\usepackage{multirow}
\usepackage{subcaption}
\usepackage{rotating}
\usepackage{csquotes}
\usepackage{enumitem}

\title{PM1: A Multimodal Foundation Model for\\ Genomes, Phenotypes, and Images at Biobank Scale}

\author{%
\textbf{\!\!\!\!Christophe Thomassin$^{1,}$}\thanks{Equal contribution.}\,\,
\textbf{Marçal Comajoan Cara$^{1,2,*}$}\,
\textbf{Margarita Geleta$^{1,2,*}$}\,
\textbf{David Bonet$^{1,3,*}$}\\
\textbf{Benet Oriol Sabat$^{4}$}\quad
\textbf{Daniel Mas Montserrat$^{1}$}\quad
\textbf{Alexander G. Ioannidis$^{1,3,}$}\thanks{Corresponding author: \texttt{contact@ioannidislab.ai}}\\[0.5em]
$^{1}$Stanford University\quad
$^{2}$University of California, Berkeley\\
$^{3}$UCSC Genomics Institute\quad
$^{4}$University of California, Los Angeles\\
}

\begin{document}

\maketitle

\begin{abstract}
   Precision medicine relies on integrating diverse patient data, including genetic variants, clinical phenotypes, and medical imaging, to inform personalized prevention, diagnosis, and treatment. However, learning general patient-level representations from these heterogeneous modalities remains challenging due to their high dimensionality and pervasive missingness. We propose \textsc{Precision Medicine 1} (PM1), a multimodal foundation model that learns patient-level representations across genetic, clinical, and imaging data from 337,129 individuals in the UK Biobank, with a focus on ocular and systemic traits. To address high data dimensionality, PM1 adopts an intermediate fusion architecture with modality-specific encoders and a shared transformer backbone, where a pathway-based genotype encoder learns compact representations of genetic variation within selected biological pathways while preserving trait-relevant variation. In addition, a contrastive loss robust to modality missingness allows PM1 to learn patient-level representations despite less than 14\% of UK Biobank participants having complete modality coverage. By partitioning modalities into interpretable tokens, PM1 enables interpretability methods to investigate known and potentially novel associations across genetic, clinical, and imaging features. Evaluated across downstream tasks, including phenotype prediction, conditional image generation, and attribution analyses, PM1 demonstrates the value of multimodal patient representations, improving predictive performance over unimodal baselines and competing methods despite heterogeneous and incomplete patient data.
\end{abstract}

\section{Introduction}

Precision medicine depends on the ability to integrate complementary views of a patient, including inherited genetic risk, clinical phenotypes, and medical imaging. Large biobanks such as the UK Biobank now provide these data at unprecedented scale~\citep{Bycroft2018}, creating opportunities to learn general-purpose patient representations that support diverse downstream tasks. However, modeling biomedical data remains challenging: genotypes contain hundreds of thousands of variants, clinical phenotypes are heterogeneous, and medical images are unstructured. Moreover, multimodal coverage is substantially incomplete, so models that require all modalities to be observed discard most participants and risk learning representations biased toward unusually well-measured individuals.

\begin{figure*}[htb!]
    \centering
    \includegraphics[width=1.0\linewidth]{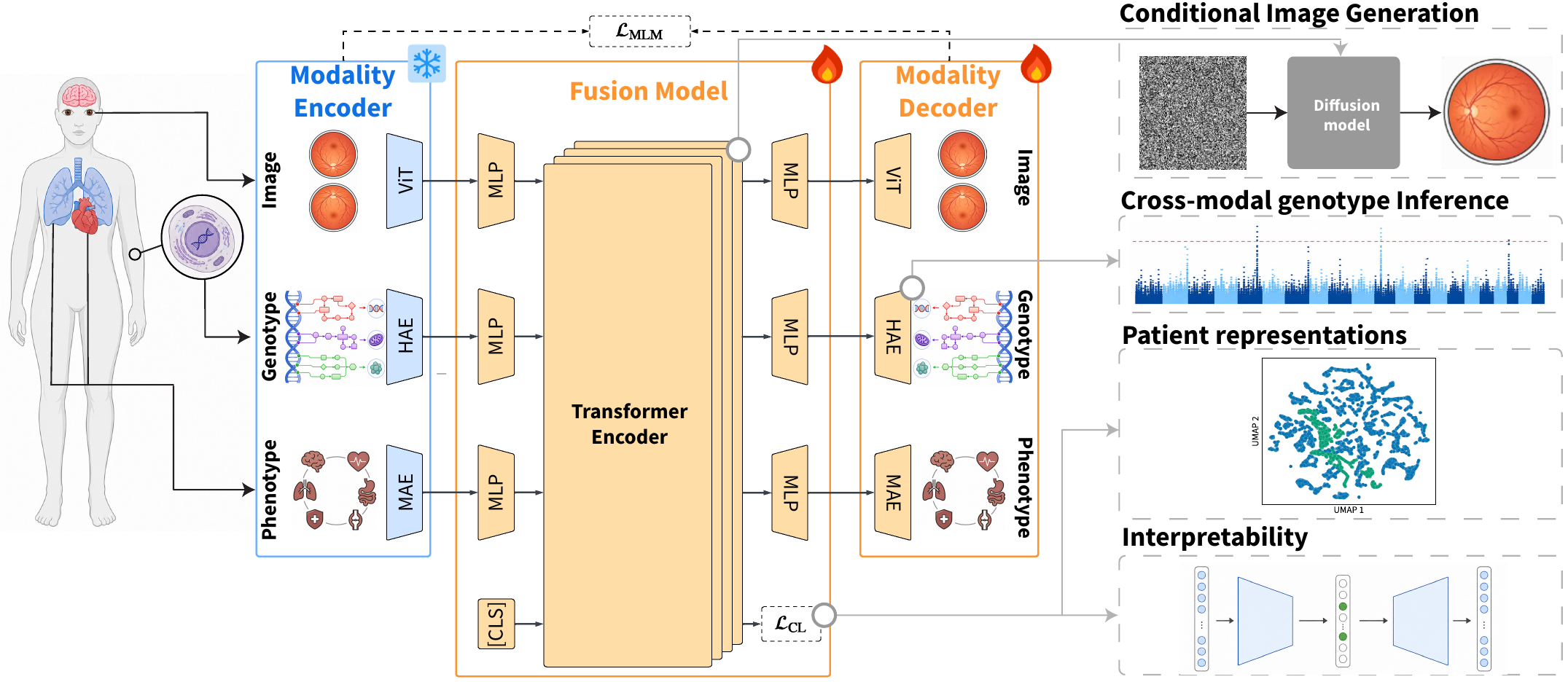}
    \caption{\textbf{Overview of PM1}. PM1 clusters genotype, phenotype, and retinal imaging data into biologically interpretable token sequences, which are projected into a shared low-dimensional space using modality-specific encoders (frozen during training) and fused by a transformer-based fusion model. A missingness-invariant contrastive loss (CL) aligns patient representations across different observed modality subsets, enabling multimodal learning despite incomplete data availability. The learned patient-level representations support downstream tasks including conditional retinal image generation, cross-modal genotype inference, and interpretability analyses.}
    \label{fig:overview}
    \vspace{-5mm}
\end{figure*}

We introduce \textsc{Precision Medicine 1} (PM1), a multimodal foundation model \cite{bommasani2021opportunities} for genomes, phenotypes, and retinal images developed using a cohort of 337{,}129 UK Biobank participants. PM1 uses modality-specific encoders to convert each data source into interpretable tokens, including pathway-level genotype tokens, clinically grouped phenotype tokens, and retinal image patch tokens, which are then fused by a transformer backbone. To integrate genetic information into PM1, we introduce a hierarchical genotype encoder that compresses genetic variants into biologically interpretable pathway embeddings while preserving trait-relevant signal. Finally, PM1 handles modality missingness by learning patient-level representations through a contrastive objective that enforces consistency across different modality subset views of a given sample. Across phenotype prediction, cross-modal reconstruction, image generation, and attribution analyses, PM1 demonstrates that biobank-scale multimodal representations can improve downstream performance while enabling interpretable investigation of genetic, clinical, and imaging associations.

\vspace{-2mm}

\section{Related Work}

\vspace{-2mm}

\paragraph{Biomedical representation learning.} Biomedical data are noisy, heterogeneous, and high-dimensional, motivating the use of representation learning for prevention, diagnosis, and treatment. 
\begin{enumerate}[label=(\roman*), leftmargin=*, nosep]
    \item Trait associations are believed to be predominantly additive, which has historically favored linear modeling approaches \citep{Visscher2021}. Tree-based models have also been benchmarked against linear methods for UK Biobank phenotype prediction~\citep{melendez2023assessing,bonet2024machine}. More recently, deep learning approaches have gained traction, including variational autoencoders for modeling population structure~\citep{geleta2026autoencoders} and sequence models for variant effect~\citep{Brixi2026,Avsec2026} and protein structure~\citep{Lin2023} prediction. For complex disease risk prediction, a key design choice is the level of biological abstraction at which genetic data are modeled, ranging from individual variants to genes and pathways \citep{GarcaGonzlez2026}. For instance, the single-cell transcriptomics method pmVAE \citep{Gut2021} organizes its latent space by biological pathways. More recent genomic sequence models~\citep{dnahnet,Avsec2026} have explored hierarchical modeling of genetic data. 
    \item Clinical phenotype data from biobanks and electronic health records are typically tabular, combining continuous and binary variables from surveys, laboratory measurements, and clinical assessments, and are often heterogeneous, sparse, and noisy. Recent work has therefore focused on robust representation learning and imputation for mixed-type tabular data. AutoComplete~\citep{an2023deep} uses a copy-mask denoising autoencoder to jointly reconstruct binary and quantitative traits, outperforming matrix-factorization methods such as SoftImpute~\citep{hastie2015matrix} and earlier deep generative models including GAIN~\citep{yoon2018gain} and HI-VAE~\citep{nazabal2020handling}. 
    \item Medical images introduce further challenges due to high dimensionality, acquisition variability, and modality diversity. In ophthalmology, models like RETFound~\citep{retfound} trained on fundus and optical coherence tomography (OCT) images can detect ocular diseases while also predicting systemic conditions, including cardiovascular and cognitive risk factors, supporting the retina as a non-invasive window into overall health.
\end{enumerate}

\paragraph{Multimodal foundation models.} Methods such as CLIP~\citep{clip} and Flamingo~\citep{flamingo} have demonstrated the power of jointly learning from diverse data modalities.
Joint modeling of heterogeneous modalities is particularly relevant to biomedicine, where multiple data types capture complementary views of a patient’s health \citep{Topol2019}.
However, recent work in the biomedical domain remains largely limited to text and image modalities \citep{khan2025comprehensive}, as seen in models like MedGemma \citep{sellergren2026medgemma}, while comparatively fewer efforts address multimodal settings that incorporate tabular and genetic data.
Early efforts toward broader integration include M-REGLE~\citep{Zhou2025MREGLE}, which performs genome-wide association studies (GWAS) on multimodal latent representations, as well as ContIG~\citep{taleb2022contig} and EVA~\citep{EVA}, which leverage contrastive learning to pair imaging with genetic data and transcriptomic with histological data, respectively.

\paragraph{Learning under missingness.} Biobank-scale biomedical datasets spanning multiple modalities are rare, and when available, many participants lack one or more modalities due to heterogeneous data collection protocols.
Consequently, restricting analyses to participants with complete modality coverage can substantially reduce the usable cohort. Classical approaches address missing data through imputation and modeling assumptions, while deep learning methods extend these ideas using techniques based on autoencoders \citep{Dias2022} and diffusion models~\citep{STEIN}. More recent work focusing on missingness in multimodal biomedical settings can be broadly categorized into three directions: extending contrastive objectives to partially observed modalities with a multi-positive InfoNCE loss~\citep{InfoNCE}, as in ContIG~\citep{taleb2022contig} and EVA~\citep{EVA}; imputing representations for missing modalities using information from similar patients~\citep{M3Care}; and using masked modeling objectives, as in AutoComplete~\citep{an2023deep}. 

\section{Method: PM1}

\subsection{Data and modality tokenization} \label{subsec:data}

PM1 is trained on genotype, clinical phenotype, and retinal color fundus photograph (CFP) data from the UK Biobank (UKB)~\citep{Bycroft2018}, a prospective cohort of 503,317 adults recruited across the United Kingdom. Following the sample quality-control criteria of \citet{Tanigawa2022}, we retained 337{,}129 unrelated participants of White British ancestry to reduce distribution shifts arising from population stratification. Details of data preprocessing, modality availability, and counts are provided in Appendix~\ref{supsec:dataproc}.

\paragraph{Phenotype tokens.}
UKB contains thousands of clinical variables spanning diagnoses, surveys, physical measurements, biomarkers, and linked medical records. Rather than treating these variables as an unstructured tabular vector, we organize 3{,}409 phenotypes into 21 biologically interpretable groups comprising 16 physiological systems, informed by the chapters of the ICD-10 classification~\cite{icd10}, and 5 non-diagnostic UKB domains, such as diet, lifestyle, and socioeconomic factors. Each group is encoded as a separate phenotype token, yielding interpretable clinical representations at the level of organ systems and health domains.

To reduce confounding by demographic and ancestry-related structure, we adjust phenotypes for age, sex, and the first ten genetic principal components. For continuous phenotypes, we fit a linear covariate model $f_C$ on the training split and use residuals $\tilde{y}=y-f_C(C)$, followed by standardization. For binary phenotypes, we fit a logistic regression producing $\hat{p}_C=\Pr(y=1\mid C)$ and represent the adjusted phenotype using Pearson residuals, $\tilde{y}=(y-\hat{p}_C)/\sqrt{\hat{p}_C(1-\hat{p}_C)}$. This adjustment encourages PM1 to learn modality-derived information beyond covariates, while retaining clinically interpretable phenotype tokens.

\paragraph{Genotype tokens.}
Single nucleotide polymorphisms (SNPs) describe common genetic variants at individual DNA base pairs. Direct modeling of genome-wide SNP data is computationally prohibitive and difficult to interpret. PM1 therefore uses a pathway-centric genotype representation motivated by the stratagenic model of complex traits, in which disease risk is concentrated in functionally relevant biological pathways~\citep{GarcaGonzlez2026}. Biological pathways define groups of genes participating in shared cellular or physiological processes. Using \texttt{PascalX}~\citep{Krefl2023}, a gene-set analysis tool that tests whether genetic association signals are enriched among genes in biological pathways, we identify pathways associated with nine selected ocular and systemic target traits in the training split (Table~\ref{tab:phenotype_mask}). This yields 298 unique pathways, each represented by one genotype token, spanning 3{,}585 genes and 183{,}034 SNPs, corresponding to 27.8\% of the 658{,}720 autosomal SNPs available in the UKB after preprocessing. Notably, this subset of SNPs largely preserves phenotype-relevant predictive signal, with \texttt{snpnet}~\citep{snpnet} showing only a 1.67\% relative reduction in average AUC across relevant traits compared with using all available SNPs (Appendix~\ref{supp:geno_data}). 

\paragraph{Image tokens.}
For the imaging modality, PM1 uses CFPs from 46,527 UKB participants, comprising 86,360 retinal images. Each CFP is processed by RETFound using its native 16$\times$16-pixel patches, whose representations are aggregated into a 4$\times$4 spatial grid of 16 tokens per eye. This reduces sequence length while retaining localized retinal structure. During early development, retaining 16 spatial tokens performed better than compressing the entire image into a single token, suggesting that global pooling discards useful spatial information. Because images are tokenized independently, PM1 naturally accommodates participants with an available image from only one eye.

\subsection{Modality encoders} \label{subsec:encoder}
Given the high dimensionality of genotype, phenotype, and imaging data, we adopt an intermediate fusion strategy in which we train an encoder--decoder pair for each modality, projecting inputs into a low-dimensional latent space that captures relevant features.

\paragraph{Genotype encoder.} PM1's genotype encoder is a hierarchical autoencoder (HAE) following the biologically inspired hierarchy nucleotides $\rightarrow$ genes $\rightarrow$ pathways to learn pathway embeddings. The resulting sparse mappings between hierarchy levels yield interpretable pathway-aligned latents while substantially reducing parameter complexity relative to a fully connected encoder.

Given SNP allele dosages $\mathbf{X}_{\text{snp}} \in \{0,1,2\}^{N \times G \times S}$ for $N$ samples and $G$ genes represented by up to $S$ SNPs, SNP embeddings are first initialized from allele dosage and positional embeddings before being hierarchically aggregated into gene and pathway representations using multi-head attention pooling (MAP) layers~\citep{SetTransformer} with invalid connections masked. We map SNPs to genes using BioMart annotations for the GRCh37 reference genome assembly~\citep{biomart}, and genes are mapped to pathways using Reactome~\citep{Reactome}. The decoder mirrors this hierarchy in reverse. An overview of the architecture can be found in Figure~\ref{supfig:genoarch}.

We train the genotype encoder as a supervised autoencoder~\citep{SupAE} using an ordinal reconstruction loss over allele dosages together with auxiliary phenotype prediction losses from pathway embeddings. The ordinal reconstruction objective preserves the discrete ordering structure of allele dosages, while phenotype supervision encourages pathway embeddings to capture disease-relevant genetic variation. The combined loss can be written as:
\begin{equation}
\mathcal{L} = \mathcal{L}_{\mathrm{ord}}(\textbf{X}_{\mathrm{snp}}, \hat{\textbf{X}}_{\mathrm{snp}}) + \lambda \sum_{k=1}^{K} \mathcal{L}_{\mathrm{aux}}(\textbf{y}^{(k)}, f_k\big(\textbf{z}_{\mathcal{P}_k}\big))
\end{equation}
where $\mathcal{L}_{\mathrm{ord}}$ denotes the ordinal regression reconstruction loss over SNP dosages, and $\mathcal{L}_{\mathrm{aux}}(\textbf{y}^{(k)}, f_k\big(\textbf{z}_{\mathcal{P}_k}\big))$ is the supervised auxiliary loss between phenotype label $y^{(k)}$ and prediction $f_k\big(\mathbf{z}_{\mathcal{P}_k}\big)$ from embeddings of associated pathways $\mathbf{z}_{\mathcal{P}_k}$ for target phenotype $k$. The hyperparameter $\lambda$ controls the trade-off between reconstruction fidelity and phenotype supervision.

\paragraph{Phenotype encoder.} The phenotype encoder is a masked autoencoder based on AutoComplete~\citep{an2023deep}, implemented as one feedforward sub-network with LeakyReLU activations for each phenotype category. Each sub-network encodes and reconstructs its assigned phenotypes, producing a fixed 64-dimensional latent vector per participant and category. Inputs are standardized within each category using the training-split means and standard deviations. During training, copy masking propagates realistic missingness patterns observed in the clinical training data by applying a donor mask to each row with probability 0.3, allowing the model to impute missing values and reconstruct unmasked inputs. For each category, we compute the reconstruction loss as the mean-squared error over the residualized phenotypes, evaluated strictly on observed and copy-masked entries. The overall training objective is the average of these losses across all categories with at least one valid entry in the batch.

\paragraph{Image encoder.} We use a RETFound~\citep{retfound} checkpoint as the backbone of our retinal image encoder, leveraging its pre-training on 904,170 unlabeled retinal images to compensate for the limited availability of labeled images in our dataset. RETFound is a state-of-the-art foundation model based on the masked autoencoder (MAE) architecture \citep{vitmae}. To align features with our data distribution, we perform a lightweight self-supervised adaptation on UKB images, which were not included in the pre-training, using the original MAE pixel-reconstruction objective. We attach low-rank adapters (LoRA) \citep{hu2021lora} to the attention projections and output projection in Vision Transformer (ViT) blocks \citep{dosovitskiy2020image}, freezing the base weights and updating only LoRA parameters.

\subsection{Fusion model}
After pre-training the modality-specific encoders, the data are represented by the latent token embeddings $z = [z^{\text{geno}}, z^{\text{pheno}}, z^{\text{img}}]$, totaling 351 tokens across all modalities. The goal of the fusion model is to align these modality-specific embeddings into a shared latent space.

\paragraph{Architecture.}
The backbone of the fusion model is a standard transformer encoder~\citep{vaswani2017attention}. After modality-wise standardization, all modality-specific token sequences are projected into a shared embedding space of dimension $d = 256$. A learnable \texttt{[CLS]} token is prepended to the combined sequence. Each token is augmented with learned positional and modality embeddings before being processed jointly by the transformer. The resulting token representations are then split back into modality-specific components, before being passed to the pretrained modality-specific decoders.

\paragraph{Training regime.} PM1 is trained in two stages, pre-training and fine-tuning. First, we pretrain the multimodal transformer using a missingness-invariant contrastive objective. Standard multimodal contrastive learning~\citep{clip,sigLIP} is designed for paired modalities that are semantically aligned, such as an image of a dog and the caption ``A photo of a dog''~\citep{clip}. In contrast, biomedical modalities often encode complementary information (e.g., a genetic risk variant and an environmental risk factor for a certain disease) and differ greatly in availability. Therefore, our goal is not only to align the modality-specific embeddings, but also to learn a shared representation that is robust to missing modalities. To achieve this, we enforce consistency of the shared \texttt{[CLS]} representation across different modality subsets of the same sample. Let $\mathcal{M}_i \subseteq \{\text{geno}, \text{pheno}, \text{img}\}$ denote the set of modalities available for sample $i$ in training batch $\mathcal{B}$. We augment the batch with $m_i = 2^{|\mathcal{M}_i|} - 1$ views $\mathcal{V}_i = \{v_{i,j}\}_{j\in \{1,...,m_i\}}$ of the sample, one for each non-empty subset $S_{i,j} \in \mathcal{S}_i = \{S \subseteq \mathcal{M}_i \mid S \neq \emptyset\}$, where view $v_{i,j}$ retains the modalities in $S_{i,j}$ and masks all remaining modalities $\mathcal{M}_i \setminus S_{i,j}$. The contrastive loss $\mathcal{L}_{CL}(\mathcal{B})$ for batch $\mathcal{B}$ is defined as:
\begin{equation} \label{eq:sigLIP}
\mathcal{L}_{CL}(\mathcal{B}) =
-\frac{1}{N_B}
\sum_{(i,j)} \sum_{(i',j') \neq (i,j)}
\log \sigma\left(
y_{(i,j),(i',j')}\bigl(
\tau \tilde{z}^\text{CLS}_{v_{i,j}} \cdot \tilde{z}^\text{CLS}_{v_{i',j'}} + b
\bigr)
\right),
\end{equation}

where $y_{(i,j),(i',j')}=+1$ if $i=i'$ and $-1$ otherwise, $\tilde{z}^\text{CLS}_{v_{i,j}} = \frac{z^\text{CLS}_{v_{i,j}}}{ ||z^\text{CLS}_{v_{i,j}}||_2}$ is the $\ell_2$-normalized \texttt{[CLS]} token of view $v_{i,j}$, $\sigma$ is the sigmoid function, $\tau$ is a learnable logit scale, $b$ is a learnable bias, and $N_B=\sum_{i\in\mathcal{B}} m_i$ is the effective number of samples in batch $\mathcal{B}$. To prevent the model from distinguishing samples based on intra-modality missingness (e.g., within the phenotype modality), we apply per-token sequence dropout to each sample representation. During distributed training, \texttt{[CLS]} tokens are gathered across all devices before computing $\mathcal{L}_{CL}(\mathcal{B})$, expanding the effective batch of negatives \citep{sigLIP2}.

To preserve fine-grained modality-specific information, we additionally optimize a masked language modeling (MLM) objective~\citep{bert} using pretrained modality-specific decoders. Randomly masked \texttt{[MASK]} tokens are reconstructed from cross-modal context, regularizing contrastive alignment and encouraging the model to capture both intra- and inter-modal dependencies and improving performance on downstream predictive tasks~\citep{sigLIP2,TIPS}. For each modality-subset view constructed for contrastive alignment, we independently resample the token-level loss mask, allowing the MLM objective to remain effective despite multiple augmented views of the same underlying sample. Both objectives are weighted equally during training.

Second, we fine-tune the network for selected downstream tasks. During fine-tuning for cross-modality prediction, we use only the decoder of the target modality and apply the corresponding reconstruction loss. For phenotype prediction, we model the target phenotype with a prediction head applied to the corresponding phenotype category token. To optimize predictive performance based on modality-derived information rather than confounding covariates such as age and sex, while properly accounting for severe class imbalance, we offset the model logits with the predicted covariate logits obtained during residualization and optimize a weighted binary cross-entropy (BCE) loss against the binary trait labels.

\section{Experiments} \label{experiments}

\subsection{Interpretability}

\begin{figure*}[htb!]
    \centering
    \includegraphics[width=0.8\linewidth]{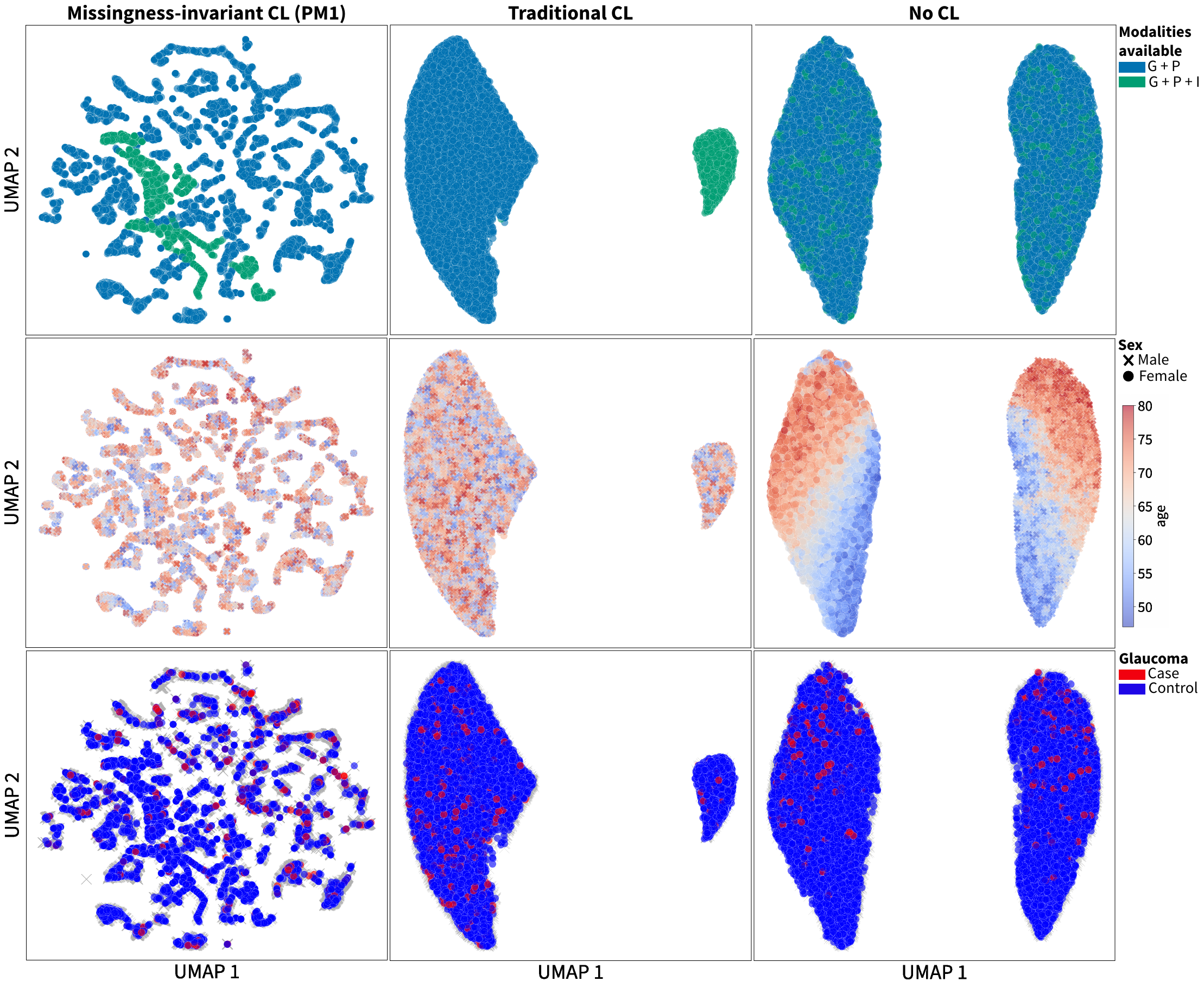}
    \caption{\textbf{PM1 latent space organization.}
UMAP projections of \texttt{[CLS]} embeddings from randomly selected samples for models trained with the proposed missingness-invariant contrastive loss, a standard pairwise contrastive loss, or no contrastive learning. Colors indicate modality availability (top), demographic covariates (middle), and glaucoma status (bottom). The proposed objective avoids modality-driven clustering while preserving clinically relevant structure.}
    \label{fig:cl_in_latent}
    \vspace{-4mm}
\end{figure*}

\paragraph{Latent space visualizations.} Multimodal foundation modeling faces severe modality imbalance, distribution shift between modality combinations, and the risk of learning demographic or acquisition-related covariates~\citep{Yang2024,Zhou2026}. In Figure~\ref{fig:cl_in_latent} we compare representations learned with our missingness-invariant contrastive objective (left column), a traditional pairwise contrastive loss (SigLIP~\citep{sigLIP}; middle column), and no contrastive learning (right column). UMAP visualizations of \texttt{[CLS]} embeddings show modality availability-dependent clustering with the SigLIP objective (top row) and separation by sex and age without contrastive learning (middle row). Our objective reduces organization by non-biological artifacts while retaining structure suggestive of clinically relevant variation (bottom row). Empirically, a linear probe predicting covariate-adjusted glaucoma status from PM1's \texttt{[CLS]} embeddings reduces the mean absolute error by 13.16\% compared with a probe trained on embeddings from the model without contrastive learning and by 5.29\% compared with a probe trained on embeddings from the model with traditional contrastive learning. Ablations evaluating the effects of contrastive and reconstruction losses on cross-modal predictive performance are provided in Appendix~\ref{supp:ablations}.

\begin{figure}
    \centering
    \includegraphics[width=\linewidth]{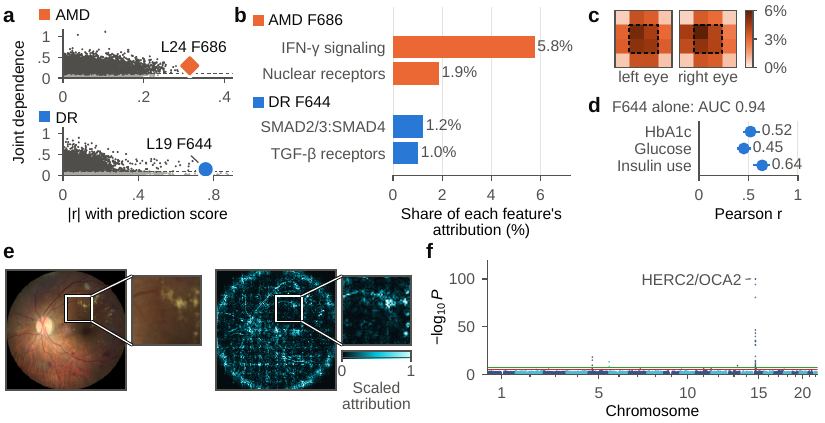}
\caption{\textbf{Clinically related inputs converge within individual SAE features, and fused image representations
carry genetic signal.}
\textbf{a)}~Feature selection on 4,603 validation participants. Each point is an active SAE feature (32 blocks
$\times$ 2,048 per model); $x$: absolute correlation with the prediction score; $y$: joint dependence
$J=\min(D_G,\max(D_I,D_P))$, where $D_m$ is the mean absolute activation change after removing
genotypes, images or phenotypes. Colored: rank~1, analyzed in b--d. 
\textbf{b--d)}~4,685 UK Biobank test participants.
\textbf{b)}~For each feature, its two highest-ranked genotype pathway tokens with more than three retained genes, as a
share of that feature's summed absolute gradient$\times$input over all 298 tokens.
\textbf{c)}~Mean absolute gradient$\times$input of F686 over the 32 image tokens, normalized to
100\% across both eyes. The central four tokens of each eye together receive 39\%.
\textbf{d)}~Pearson correlations of F644 with glycemic inputs (95\% bootstrap intervals). The AUC ranks DR cases
against controls by F644 activation alone.
\textbf{e)}~Gradient attribution of the DR prediction score (not an SAE feature) for one
CFP with DR (genotype and phenotype masked) from EyePACS. Left, the unaltered CFP; right,
attribution map.
\textbf{f)}~GWAS of the first
ten principal components of the fused image tokens in UK Biobank. Lines: $P=5\times10^{-8}$ and $10^{-5}$.}
    \label{fig:mechint}
\vspace{-5mm}
\end{figure}

\paragraph{Sparse feature analysis and image saliency.}
\label{sec:mechint}

We trained a TopK sparse autoencoder (SAE, with 2,048 features, at most 128 active)~\citep{huben2024sparse,gao2025scaling} on the 256-dimensional residual stream activation of the \texttt{[CLS]} token of each of the 32 transformer blocks of models fine-tuned for age-related macular degeneration (AMD) and diabetic retinopathy (DR). For each model, we analyze the top-ranked feature that both correlated with the prediction and depended on genotypes and at least one other modality (Figure~\ref{fig:mechint}a). More details about this analysis are in Appendix \ref{app:sae}.

We find that higher activation of feature L24~F686 in the AMD model is associated with lower prediction scores in the 4,685 test participants who have all three modalities. Under gradient$\times$input
attribution~\citep{shrikumar2017learning}, IFN-$\gamma$ signaling and nuclear-receptor signaling were highly
attributed genotype pathway tokens (Figure~\ref{fig:mechint}b, top), and replacing either with its validation average changed F686 activation more than replacing matched control tokens. IFN-$\gamma$ is implicated in inflammation in AMD~\citep{jiang2013immuno}, and the nuclear-receptor token includes \textit{PPARD} and the LXR genes \textit{NR1H2}/\textit{NR1H3}, regulators of retinal lipid handling studied in AMD  \citep{choudhary2016ppar,choudhary2020lxrs}. The image attribution of F686  is concentrated on central tokens (Figure~\ref{fig:mechint}c), consistent with the position of the macula.

For the diabetic eye disease feature L19~F644, gradient attribution highlighted the SMAD2/3:\allowbreak SMAD4 transcription and TGF-$\beta$ receptor signaling pathway tokens (Figure~\ref{fig:mechint}b, bottom), which have been implicated in DR~\citep{hirase1998transforming,gerhardinger2009transforming,korhonen2021proliferative}. Replacing either token with its average across validation participants changed F644 activation more than the same replacement applied to matched control tokens. F644 activation
alone separated the cases from controls with an AUC of 0.94 and correlated with the glycemia-related phenotype inputs HbA1c, glucose and insulin use (Figure~\ref{fig:mechint}d). Glycemia is known to drive DR risk~\citep{diabetes1995relationship}.

Furthermore, we use Integrated Gradients~\citep{sundararajan2017axiomatic} to compute a saliency map for an image of a participant with DR (Figure~\ref{fig:mechint}e) from the EyePACS dataset \citep{eyepacs}. The attribution overlaps yellow deposits consistent with hard exudates, lipid-rich retinal deposits seen in DR~\citep{lim2025diabetic}. The saliency map also shows patch-grid structure, a pattern also observed in our base RETFound controls (Appendix \ref{app:saliency}) and previously reported in ViT attribution maps \citep{wrobel2026dave}. 

\paragraph{Image embedding GWAS.}
To probe whether PM1's multimodal embeddings encode biologically meaningful structure, we performed a GWAS on the first 10 principal components of the image tokens transformed by the fusion model using PLINK 2 \citep{plink2} and identified genome-wide hits at the \textit{HERC2}/\textit{OCA2} locus on Chromosome 15 (Figure~\ref{fig:mechint}f). Variant rs1129038 is part of a well-established \textit{HERC2}/\textit{OCA2} pigmentation haplotype. Fine-mapping studies identified rs1129038 and the nearby regulatory variant rs12913832 as strongly associated with blue/brown eye color, and functional assays implicate a \textit{HERC2} regulatory element in modulation of \textit{OCA2} promoter activity \citep{eiberg2008blue,sturm2008single}. This locus is strongly predictive of blue eye color in European populations and has been interpreted as part of a common founder haplotype associated with blue eyes \citep{eiberg2008blue}. The \textit{HERC2}/\textit{OCA2} region has also been implicated in ocular phenotypes such as primary angle-closure glaucoma, possibly through mechanisms related to pigmentation or ocular biometry \citep{luben2025pacg}. A second variant, rs1667394, is an intronic \textit{HERC2} SNP previously associated with pigmentation traits and proposed to influence pigmentation through effects on \textit{OCA2} expression or linkage with functional \textit{OCA2} variants \citep{sulem2007genetic}.

\subsection{Predictive performance}

\paragraph{Genotype encoder.}

\begin{figure*}[htb!]
    \centering
    \includegraphics[width=\linewidth]{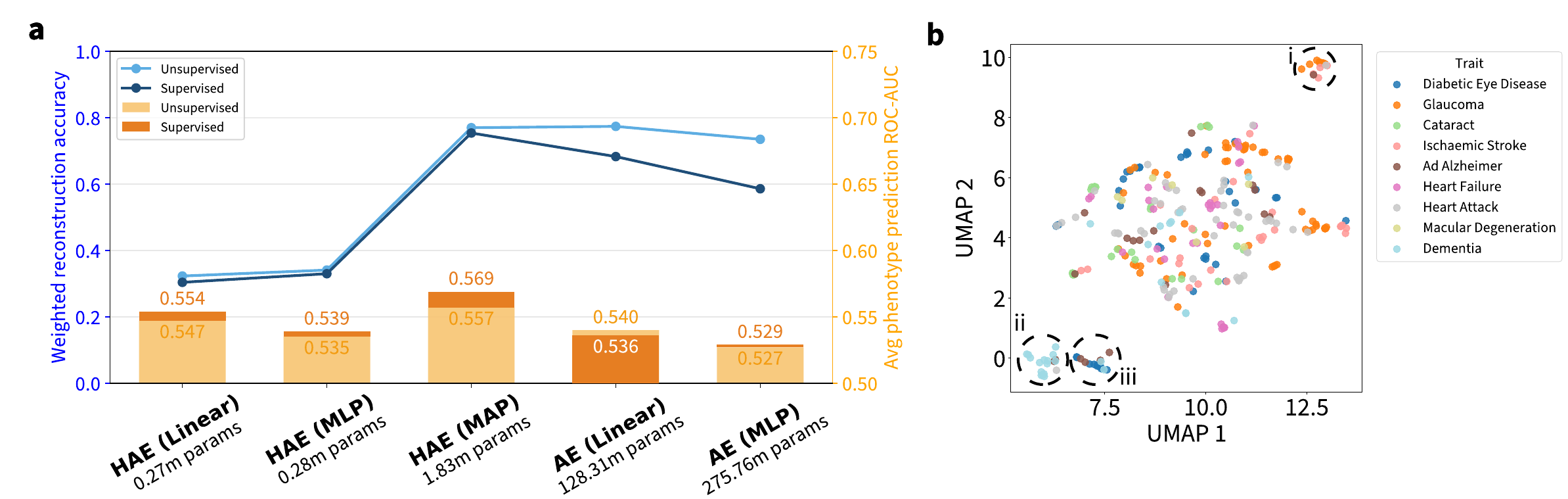}
    \caption{\textbf{Benchmarking and biological organization of pathway embeddings.}
\textbf{a)} Comparison of genotype encoder architectures under unsupervised and supervised training. Blue lines show weighted SNP reconstruction accuracy (left axis), and orange bars show average phenotype prediction AUROC (right axis). Parameter counts can be found beneath each architecture. The proposed HAE-MAP achieves the best tradeoff between reconstruction accuracy, phenotype prediction, and parameter efficiency. \textbf{b)} UMAP projection of pathway embeddings learned by the supervised HAE-MAP model. The three clusters (i-iii) may reflect pleiotropic disease mechanisms involving (i) vascular wall interactions, (ii) neurotrophin signaling, and (iii) glucose metabolism.}
    \label{fig:geno_enc_bmarks}
    \vspace{-2mm}
\end{figure*}

To evaluate the effectiveness of our hierarchical genotype encoder, we benchmarked reconstruction accuracy and downstream phenotype prediction against autoencoder baselines and HAE ablations in supervised and unsupervised settings (Figure \ref{fig:geno_enc_bmarks}a). The proposed hierarchical autoencoder with MAP layers (HAE-MAP) achieved the best tradeoff between reconstruction fidelity, predictive performance, and parameter efficiency. Under auxiliary phenotype supervision, HAE-MAP improved downstream prediction performance by 27.78\% above chance over the best competing method across nine traits while maintaining high SNP reconstruction accuracy (75.4\%, only 2.1 points below the unsupervised setting). Owing to hierarchical pooling and parameter sharing, HAE-MAP additionally required two orders of magnitude fewer parameters than fully connected autoencoders.

We further compared phenotype prediction performance against snpnet~\citep{snpnet}, a state-of-the-art polygenic risk score baseline (Supplementary Figure~\ref{supfig:snpnet}). Despite relying on highly compressed pathway-level embeddings, the encoder outperformed snpnet on five of nine phenotypes.

To assess whether the learned latent space captures biologically meaningful structure, we visualized pathway embeddings using UMAP (Figure \ref{fig:geno_enc_bmarks}b). Many pathways are expected to be associated with multiple traits, so pathway embeddings need not form discrete, disease-specific clusters. Still, we observe that selected pathways organize into disease-related clusters (i-iii), suggesting that the model learns shared biological programs across related ocular and systemic phenotypes. Representative enrichments included vascular wall interaction pathways involving \textit{CAV1} for glaucoma and cardiovascular diseases, neurotrophin signaling for dementia and Alzheimer’s disease, and glucose metabolism pathways for diabetic eye disease. A complete analysis of these clusters, including gene ontology enrichment and the biological relationships between associated traits, is provided in Appendix~\ref{supsec:cluster}.

We additionally examined phenotype decision boundaries in embedding space by computing the difference between average pathway embeddings for cases and controls and projecting these differences using PCA (Figure \ref{fig:pway_umap_by_pvalue}). For glaucoma, four significantly associated pathways are clearly separated along PC2 ($p < 2 \times 10^{-3}$). Gene ontology analysis reveals strong enrichment for pathways related to evasion of oxidative stress-induced senescence ($p = 6 \times 10^{-6}$), consistent with the established role of oxidative stress and cellular senescence in glaucoma pathogenesis~\citep{Zhang2024}.

\paragraph{Phenotype prediction.}

\begin{figure*}[htb!]
    \centering
    \includegraphics[width=0.8\linewidth]{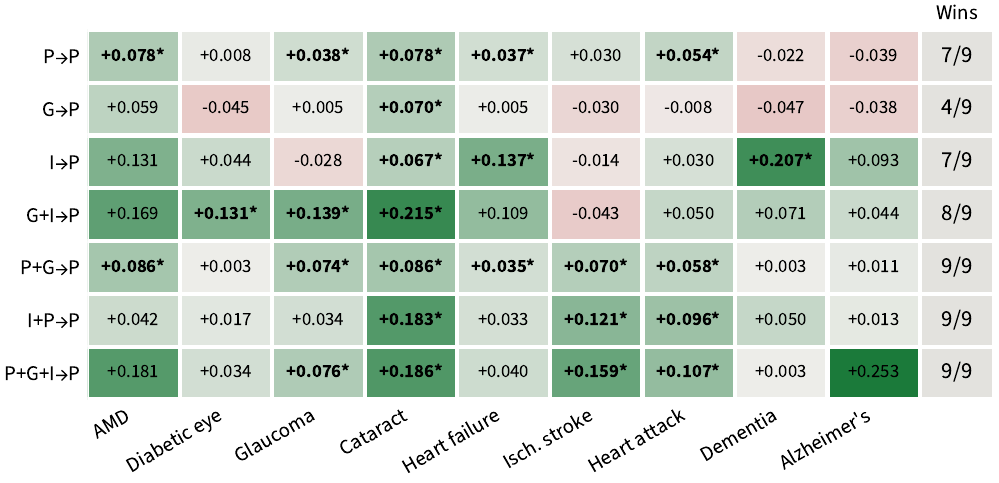}
    \caption{\textbf{AUROC improvement of PM1 over the best baseline in phenotype prediction across nine ocular, cardiovascular, and neurodegenerative traits.} Each cell shows the difference in AUROC between PM1 and the best-performing baseline for each phenotype and input modality combination (P: phenotype, G: genotype, I: retinal image). Positive values (green) indicate that PM1 outperforms the best baseline. Bold values marked with an asterisk indicate statistically significant differences from a approximate two-sided $z$-test on the AUC difference (with Benjamini--Hochberg correction across all 63 comparisons, FDR $<0.05$). The {\lq Wins\rq} column counts the phenotypes for which PM1 achieves higher AUROC than the best baseline.}
    \label{fig:pheno_pred_diff}
    \vspace{-4mm}
\end{figure*}

We evaluated PM1 on phenotype prediction against traditional machine learning baselines, namely $\ell_1$-regularized linear models~\citep{lasso}, XGBoost~\citep{chen2016xgboost}, MLPs, and CNNs fitted on the modality-specific embeddings fed into the Transformer backbone (concatenated for multimodal settings), as well as specialized models fitted on raw inputs, snpnet~\citep{snpnet} for genotype inputs, MedGemma~1.5~\citep{sellergren2026medgemma} for phenotype and image inputs, and ContIG~\citep{taleb2022contig} for genotype and image inputs. Across nine ocular, cardiovascular, and neurodegenerative disease targets (Table \ref{tab:phenotype_mask}) and under seven input-modality combinations, including both uni- and multimodal inputs, PM1 achieves the best average rank across every input-modality configuration and outperforms the best competing method in 53 of 63 prediction settings (Figure~\ref{fig:pheno_pred_diff}). Gains were particularly consistent for ocular traits, for which retinal images are highly predictive, with PM1 outperforming the strongest baseline in 26 of 28 tasks. Its advantage was smallest with single-modality inputs, winning 18 of 27 tasks, including only 4 of 9 genotype-only tasks where $\ell_1$-regularized linear models remained competitive, achieving the highest AUCs for phenotypes with oligogenic trait architecture such as Alzheimer's disease~\citep{oligoad}. In multimodal settings, PM1 wins all but one task. Notably, its mean improvement over the best baseline grew as more input modalities became available, from +0.033 AUROC with one modality to +0.070 with two and +0.115 with all three, suggesting PM1 effectively integrates complementary information across modalities. Per-model performance for PM1 and all competing methods, including 95\% confidence intervals, is provided in Table~\ref{suptab:pheno_preds}.

\subsection{Additional downstream tasks}\label{downstream}

\begin{figure}
    \centering
    \includegraphics[width=\linewidth]{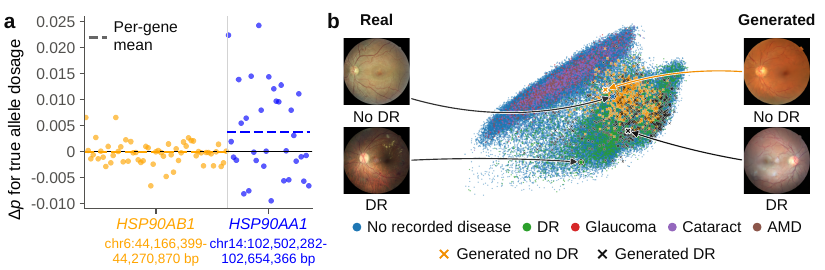}
    \caption{\textbf{PM1-conditioned multimodal synthesis.} \textbf{a)} Difference in predicted probability assigned to the ground-truth allele dosage ($\Delta p$) between phenotype-conditioned and control forward passes for SNPs in genes \textit{HSP90AB1} and \textit{HSP90AA1} within the AMD-associated pathway R-HSA-9834752 (Respiratory syncytial virus genome replication). Each point represents a SNP, grouped by gene. Dashed lines indicate the per-gene mean $\Delta p$. \textbf{b)} 
    Real and PM1-conditioned generated retinal images projected onto the same two principal components (PCs) of PM1 image embeddings. Circles denote real images, colored by recorded disease. Orange and black crosses denote images generated with the diffusion model conditioned on no DR and DR, respectively. Arrows connect the four displayed images to their projections. The two PCs explain 32.3\% of the variance in the real-image embeddings.}
    \vspace{-4mm}
    \label{fig:pway_diff}
\end{figure}

\paragraph{Cross-modal genotype prediction.} To evaluate whether the model leverages phenotype information to infer genotype-level disease associations, we tested whether conditioning on a disease phenotype changes the probability assigned to the observed allele dosage at variants in a disease-associated pathway. Specifically, we predict allele dosages for variants in the AMD-associated pathway R-HSA-9834752 (respiratory syncytial virus genome replication, $p = 2.8 \times 10^{-3}$) across all test-set AMD cases and an equal number of random controls with the AMD diagnosis either masked or visible, while the remaining genotype and imaging tokens are visible in both conditions. Unmasking the phenotype token encoding AMD left the probability assigned to the true allele dosage essentially unchanged for variants in gene \textit{HSP90AB1} (average $\Delta p \approx 0$, gene-level $p=0.17$), but increased it for variants in AMD-associated gene \textit{HSP90AA1} (average $\Delta p = 0.0047$, gene-level $p=0.0016$, Figure~\ref{fig:pway_diff}a), which has been proposed as a regulator of RPE senescence in AMD~\citep{Xing2021}.

\paragraph{Image synthesis.}

As an additional example of downstream tasks to evaluate the richness of the learned multimodal representations, we train a conditional diffusion model for retinal image synthesis using DDIM \citep{ddim} and a U-Net backbone \citep{unet} using data from both UKB \citep{ukbimaging} and EyePACS \citep{eyepacs}, which also provides CFP and diabetic retinopathy labels (EyePACS data were used only for the saliency map and the diffusion experiment in this study, although RETFound pretraining included unlabeled EyePACS images~\citep{retfound}). We synthesize 50{,}000 retinal images (25{,}000 healthy and 25{,}000 with diabetic retinopathy) (Figure~\ref{fig:pway_diff}b). To evaluate the synthetic data, we train a ResNet-50~\citep{he2016deep} exclusively on the generated images. When tested on held-out real images from UKB and EyePACS, it achieves an AUROC of 0.86. The generated images have a Fréchet Inception Distance (FID) of 49.09 and a Kernel Inception Distance (KID) of 0.052. In the PCA projection of PM1 image embeddings, the generated DR and non-DR images show some separation, broadly consistent with the distribution of real images (Figure~\ref{fig:pway_diff}b). Despite the limited training data and relatively small diffusion model, the generated images retain enough disease-related information to train a classifier that generalizes to real retinal images. The DR-conditioned example also shows whitish regions resembling cotton-wool spots, a known symptom of DR \citep{lim2025diabetic}, although blurring and loss of fine vascular detail remain visible in the generated examples. Larger diffusion models trained on more data may help improve image quality and anatomical fidelity.

\section{Conclusion}

We introduced PM1, a multimodal foundation model for learning patient-level representations from genomes, clinical phenotypes, and retinal images at biobank scale. By combining modality-specific tokens with a shared transformer backbone, PM1 provides a scalable framework for integrating heterogeneous biomedical data under substantial modality missingness. Results across cross-modal prediction, image synthesis, and interpretability analyses support the value of combining complementary modalities. However, our evaluation is limited to UKB participants of European ancestry and to ocular and systemic traits, restricting generalizability to other populations and clinical settings. Substantial modality missingness and class imbalance may further limit performance, particularly for rare conditions. Moreover, genotype pathways were selected based on associations with the nine target traits, potentially limiting generalization to unseen phenotypes. The diffusion experiment remains exploratory, with potential confounding from differences in population characteristics and imaging acquisition between UKB and EyePACS \cite{muller2025disentangling}. We also explore only a subset of possible downstream tasks. Finally, freezing the modality encoders precludes end-to-end optimization (Appendix~\ref{supp:lim}). Future work will validate PM1 across diverse ancestries and traits, extend it to additional modalities (imaging, molecular, wearable sensor, and longitudinal time-series data), evaluate it on a broader range of downstream tasks, and more systematically assess interpretability and robustness, moving toward even more generalizable and clinically useful multimodal patient representations.

\section*{Data and Code availability}

The UK Biobank raw data can be obtained through a data access application available at \url{https://www.ukbiobank.ac.uk}. EyePACS data are publicly available (\url{https://www.kaggle.com/competitions/diabetic-retinopathy-detection}), although restrictions might apply. The source code of PM1 is available at \url{https://github.com/AI-sandbox/pm1}.

\begin{ack}

We thank the UK Biobank and its participants and the NHS. This work uses data provided by patients and collected by the NHS as part of their care and support. This research has been conducted using the UK Biobank Resource under Application Number 24983. We also thank EyePACS and its participants for providing retinal imaging data used in our image saliency map and synthesis experiments. MCC was supported by a fellowship from \enquote{la Caixa} Foundation (ID 100010434, code B006360)
during part of the development of this project. AGI and DMM have shares in Galatea Bio, Inc. The remaining authors declare no competing interests.

\end{ack}

{\small
\bibliographystyle{unsrtnat-clean}
\bibliography{references}
}

\newpage

\appendix

\section{Extended Limitations}\label{supp:lim}
While PM1 demonstrates strong performance across a range of multimodal inference tasks, several limitations exist.

\paragraph{Data limitations.} First, our dataset is derived from the UK Biobank \citep{Bycroft2018}, which significantly overrepresents individuals of European ancestry. To avoid introducing bias from severely underrepresented groups and the resulting distribution shift, we restrict our analysis to individuals of White British ancestry, who constitute approximately 67\% of the UK Biobank participants. While this choice improves model performance, it substantially limits the representativeness of our model. Consequently, PM1 may exhibit reduced performance when applied to more diverse populations, potentially exacerbating existing health inequalities. Addressing this limitation requires extending PM1 and similar approaches to more diverse cohorts, such as the All of Us Research Program~\citep{AoU}. In addition, future work may explore mitigation strategies including domain adaptation techniques \citep{Muneeb2022,popgenadapt} or population-conditional resampling \citep{bonet2024machine}.

Second, within our current setting, data availability across modalities is highly unbalanced, with substantial modality missingness across samples. In addition, many phenotypes exhibit strong class imbalance, as evidenced by a high control-to-case ratio for most target phenotypes. These factors can bias model training and limit the ability to learn robust and generalizable representations, particularly for rare conditions and underrepresented data modalities.

Third, we deliberately restrict PM1 to CFPs and hence tailor downstream tasks to related ocular and systemic phenotypes. This design choice allows us to establish a clear proof of concept while remaining feasible given current data and computational constraints. However, it inherently limits the scope of the learned representations, which do not capture complementary physiological information available from other modalities. Extending PM1 to incorporate a broader range of imaging data (e.g., full-body CT scans, MRI, PET imaging, ultrasound, OCT) and additional modalities such as time-series signals (e.g., ECG, EEG, continuous glucose monitoring), physiological measurements (e.g., blood pressure, spirometry), and molecular data (e.g., proteomics, metabolomics) is a critical next step toward learning more comprehensive patient representations.

\paragraph{Architectural limitations.} We train PM1 using an intermediate fusion approach, first obtaining modality-specific embeddings by learning per-modality encoders, before freezing their weights and training the fusion transformer. While this design is computationally efficient and ensures meaningful representations for each modality, it may lead to suboptimal alignment in the shared representation space. Future work should explore joint training strategies, in particular early fusion approaches, as demonstrated in recent vision-language models~\citep{4m,chameleon}.

PM1 also lacks inherent interpretability, which limits its transparency in clinical settings. While we show that post-hoc interpretability techniques can provide partial insights into model behavior, they do not offer guarantees about the underlying decision-making process. Advancing interpretability will be critical for real-world deployment and could involve both more systematic use of post-hoc analysis tools and the integration of inherently interpretable model architectures, such as cross-layer transcoders~\citep{anthropic2025attributiongraphs}.

\section{Ethical implications and societal impacts} \label{appendix:ethics}

The development of multimodal biomedical models such as PM1 raises ethical considerations around privacy, fairness, and responsible downstream use. PM1 integrates genetic, clinical, and retinal imaging data, all of which can encode sensitive information about health status, ancestry, and disease risk. Although our work is intended as a research demonstration rather than a deployable clinical system, this and similar models could eventually influence clinical decisions. It is therefore important to consider both their potential benefits and their limitations.

\subsection{Potential Risks}

\paragraph{Privacy and re-identification risks.}
PM1 is trained on sensitive biomedical data, including genotypes, clinical phenotypes, and retinal images. Although UK Biobank data are de-identified at the source~\citep{Bycroft2018}, learned representations may still encode information that is private or difficult to fully anonymize. In particular, if model weights, embeddings, or prediction APIs were released without adequate safeguards, there could be risks of information leakage through model inversion or membership-inference attacks~\citep{Fredrikson2015}.

The model's cross-modal prediction capabilities also raise questions about the sensitivity of inferred information. For example, if genetic or disease-related signals can be partially inferred from retinal images or clinical phenotypes, then non-genetic data may reveal information that individuals or institutions would otherwise treat as genetically or medically sensitive. This is especially relevant in contexts involving insurance, employment, or access to care, where genetic and health-related information may be subject to legal or ethical protections~\citep{Moreau2019,gina}. Future work should therefore evaluate what information is recoverable from learned representations and consider technical safeguards such as restricted access, privacy-preserving training, auditing, and mechanisms for data removal or model ``forgetting'' when appropriate~\citep{carrillo2025synthetic}.

\paragraph{Representational bias and health disparities.}
A limitation of PM1 is that the current model is trained on individuals of White British ancestry. This restriction reduces confounding from population stratification and therefore improves homogeneity of the study cohort, but also limits the generalizability of the learned representations. Genetic architecture, disease prevalence, environmental exposures, healthcare access, and clinical measurement patterns can vary across populations. As a result, a model trained in this setting may perform worse, or behave differently, when applied to more diverse cohorts~\citep{Martin2019}. This limitation is especially important because biomedical models can reinforce existing disparities if they are evaluated or deployed outside the populations for which they were developed. Future work could investigate mitigation strategies such as domain adaptation, population-aware evaluation, and sampling or reweighting methods designed to improve robustness across demographic groups~\citep{Muneeb2022,popgenadapt,bonet2024machine}.

Bias may also arise from patterns of missingness in the underlying data. In biobank-scale datasets, measurements are often not missing at random: some modalities or clinical variables may be collected more frequently for particular subgroups, health conditions, or clinical pathways. Models trained on such data can learn correlations that reflect data-collection processes rather than biological relationships~\citep{carrillo2025synthetic}. Although PM1 explicitly addresses modality missingness during training, further work is needed to characterize how missingness patterns affect learned representations and downstream predictions.

\subsection{Potential Benefits}

\paragraph{Supporting scalable biomedical analysis.}
Multimodal models such as PM1 may support scalable analysis of complex biomedical data by combining complementary information from genetics, clinical phenotypes, and medical imaging. In settings where a full set of measurements is unavailable, models that can operate under modality missingness may help researchers make better use of partially observed cohorts. More broadly, retinal imaging and other relatively accessible modalities may provide useful signals about systemic health, although such applications require careful validation before clinical use~\citep{Poplin2018}.

\paragraph{Improving risk modeling and personalized medicine.}
By integrating genetic predisposition, clinical history, and imaging-derived features, multimodal representations may support more comprehensive disease-risk modeling. Such models could help identify combinations of signals that are difficult to capture using any single modality alone. In the long term, this may contribute to earlier diagnosis, improved patient stratification, and more personalized prevention or treatment strategies, provided that performance, calibration, and fairness are demonstrated across clinically relevant populations~\citep{acosta2022multimodal}.

\paragraph{Accelerating biomedical discovery.}
PM1 also illustrates how multimodal representations can be used as tools for biomedical discovery. For example, attribution analyses, embedding-derived GWAS, and cross-modal reconstruction can help identify relationships between genetic pathways, retinal structure, and clinical phenotypes. Related work suggests that interpretability methods applied to learned biomedical representations can generate hypotheses about disease mechanisms~\citep{goodfire2026alzheimers,Chen2022}. These uses should be viewed as hypothesis-generating rather than confirmatory, and findings from model-based analyses should be validated with independent datasets and established statistical or experimental methods.

\section{Supplementary Figures}

\begin{figure*}[htb!]
    \centering
    \includegraphics[width=0.8\linewidth]{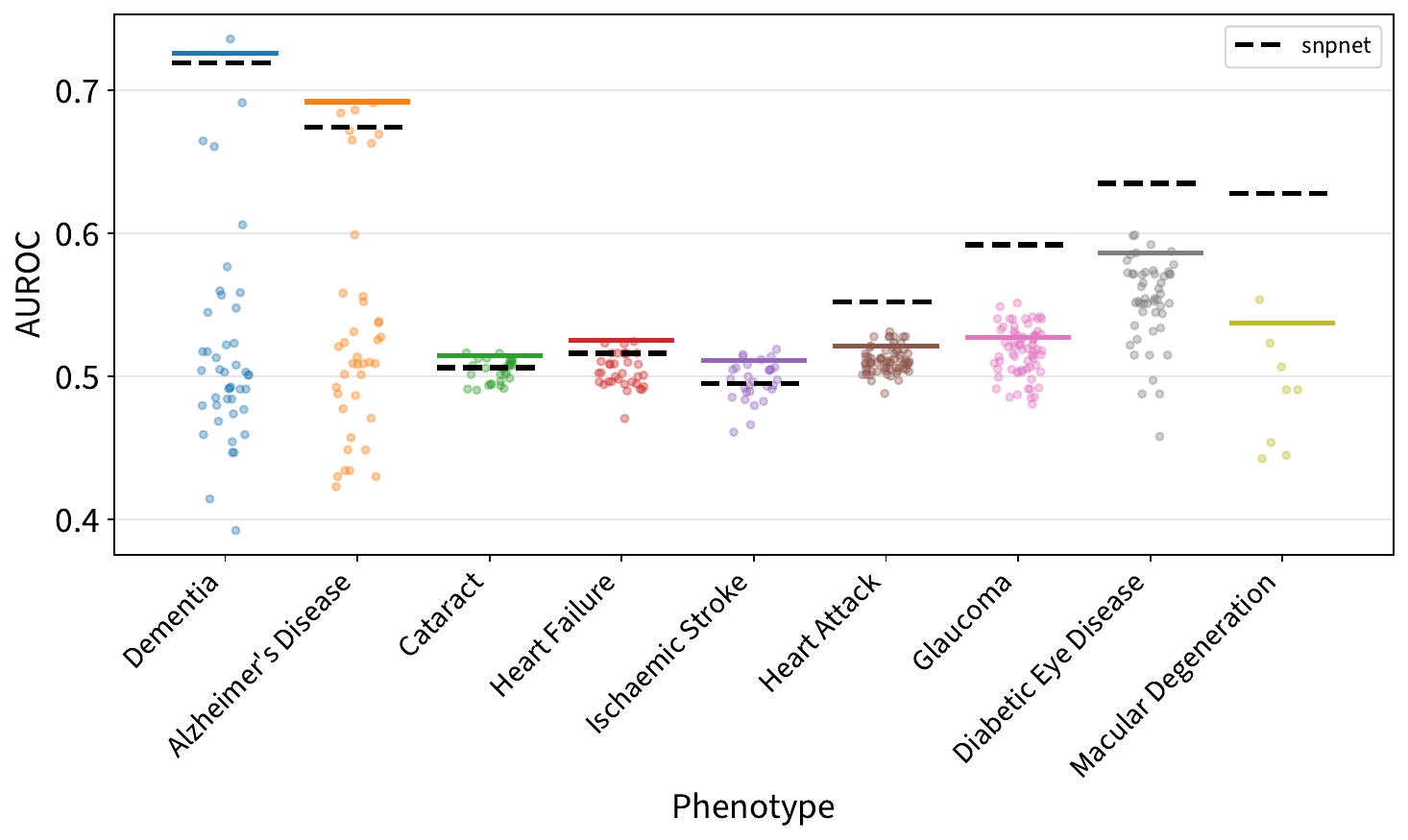}
    \caption{\textbf{Comparison of pathway-level phenotype prediction against snpnet.}
Comparison of phenotype prediction performance between pathway-level embeddings from the proposed hierarchical genotype encoder and snpnet~\citep{snpnet}. Colored points denote AUROC values for associated pathways, with horizontal colored lines indicating the AUROC of the average of all per-pathway predictions obtained by training a linear model on the pathway embeddings. Dashed black lines correspond to snpnet's performance, when limited to the same variants used by the genotype encoder. Our proposed approach outperformed snpnet on five of nine phenotypes.}
    \label{supfig:snpnet}
\end{figure*}

\begin{figure*}[htb!]
    \centering
    \includegraphics[width=0.6\linewidth]{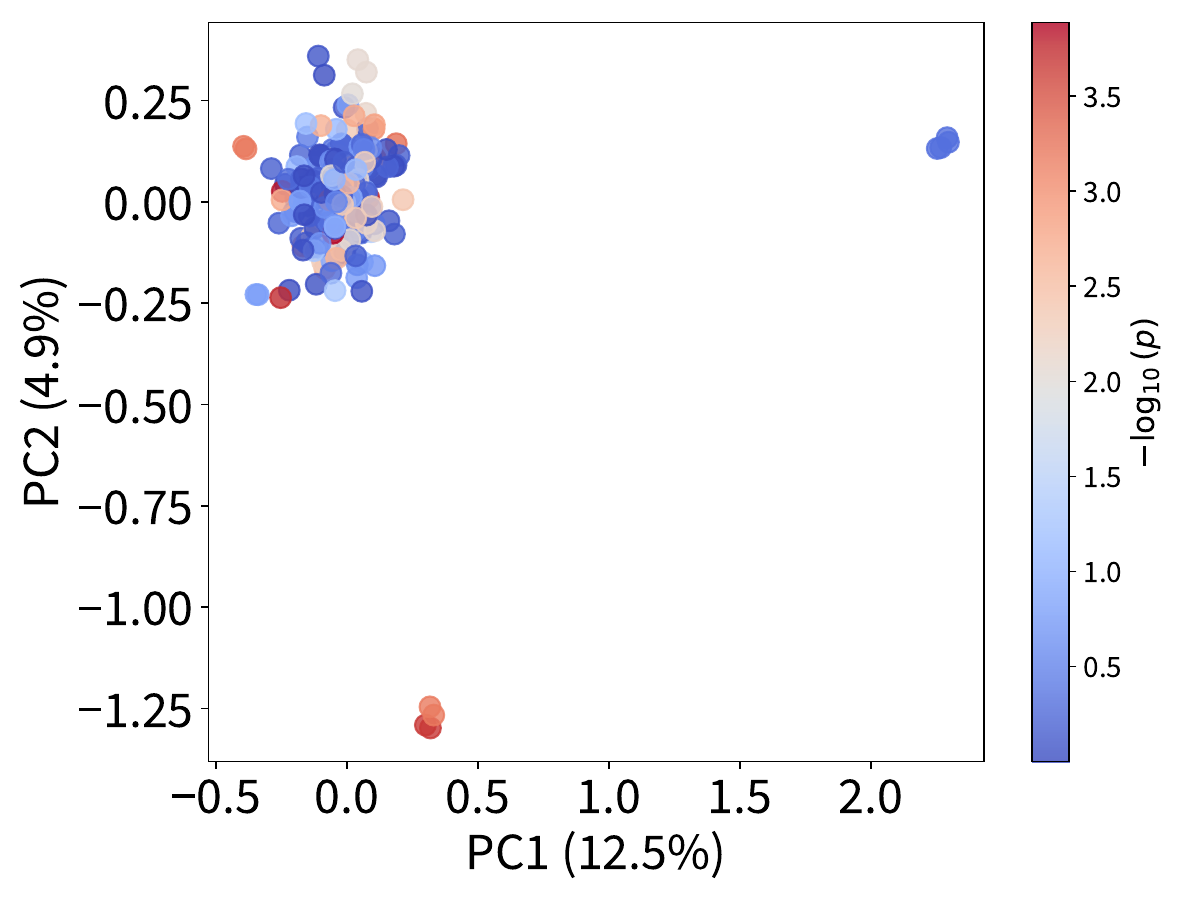}
    \caption{\textbf{Phenotype decision boundaries in pathway embedding space.} PCA projection of case–control pathway embedding differences for glaucoma. Each point represents a pathway and is colored by glaucoma association significance ($-\log_{10}(p)$). Four significantly associated pathways separate strongly along PC2 ($p < 2 \times 10^{-3}$) and are enriched for pathways related to evasion of oxidative stress-induced senescence, consistent with known glaucoma pathogenesis~\citep{Zhang2024}.}
    \label{fig:pway_umap_by_pvalue}
\end{figure*}

\begin{figure*}[htb!]
    \centering
    \includegraphics[width=1.0\linewidth]{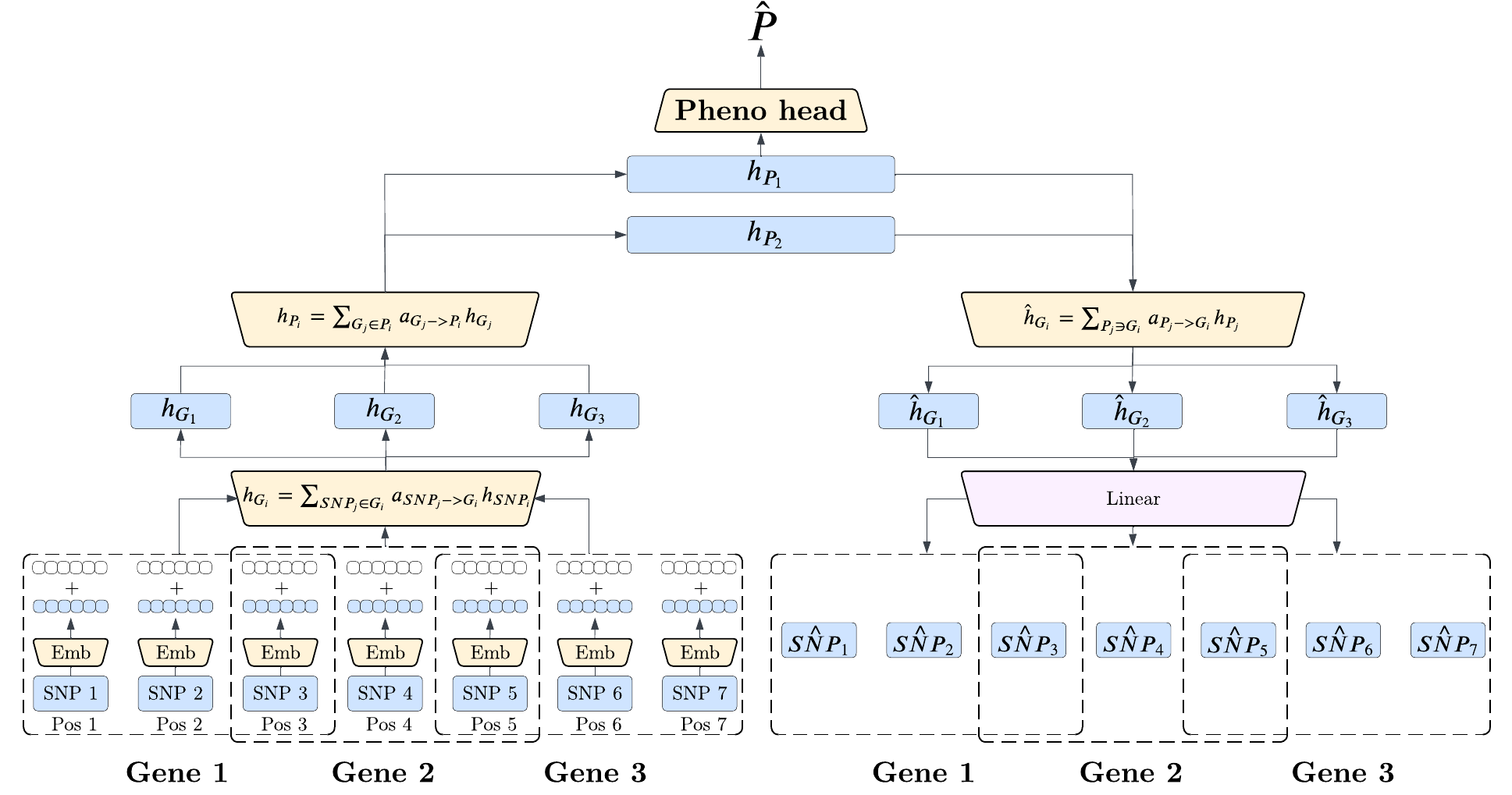}
    \caption{\textbf{Hierarchical genotype encoder architecture.}
Overview of the hierarchical genotype encoder used in PM1. SNP allele dosages are first embedded using dosage and positional encodings before being hierarchically aggregated into gene and pathway representations using multi-head attention pooling (MAP) layers. Sparse biologically derived mappings constrain attention between SNPs, genes, and pathways, yielding interpretable pathway-aligned latent representations while substantially reducing parameter complexity. The decoder mirrors this hierarchy in reverse to reconstruct SNP-level allele dosages using an ordinal regression objective, while auxiliary phenotype heads supervise pathway embeddings toward disease-relevant genetic variation.}
    \label{supfig:genoarch}
\end{figure*}

\section{Data Processing} \label{supsec:dataproc}

\subsection{Data} \label{subsec:data_supp}

Patient health is captured by diverse data modalities~\citep{Topol2019}, yet only a limited number of large-scale biobanks provide such multimodal coverage. Among them, the UK Biobank (UKB)~\citep{Bycroft2018} stands out as a suitable resource for PM1. The study of 500,000 adults aged 40--69
recruited across the UK in 2006--2010 encompasses a rich combination of genotype, phenotype, and medical imaging data. To demonstrate the benefits of multimodal modeling for precision medicine within a clinically coherent domain and under limited resources, we focus on color fundus photographs (CFPs) as the imaging modality and tailor downstream tasks to related ocular and systemic phenotypes. We further restrict the analysis to 337,129 individuals of White British ancestry to mitigate distribution shifts arising from population stratification. Finally, to reduce the computational requirements of PM1 and enable interpretability, we preprocess each data modality into a set of relevant and interpretable tokens.

\subsubsection{Phenotype data}

\paragraph{Preprocessing.} Participants of the UKB are linked to longitudinal medical records and underwent extensive baseline phenotyping including surveys, physical measurements, and
biomarker assays, yielding a total of 3{,}409 phenotypes. For preprocessing, we adopt the phenotype preprocessing pipeline of the Global Biobank Engine (GBE) \citep{McInnes2019}, which standardizes continuous traits to zero mean and unit variance and removes outliers exceeding five standard deviations from the mean. To adjust for potential confounding by age, sex, and population structure, we residualize all phenotypes on age, sex, and principal components (PC1–PC10) by fitting trait-specific covariate models in the training split~\citep{Mefford2012}. We use out-of-fold predictions to residualize the training set. Continuous traits are residualized and standardized, while for binary traits we fit logistic regression models and compute Pearson residuals. 

\paragraph{Tokenization.} The UK Biobank provides its own grouping of data fields, but this grouping mixes physiological systems, phenotype types, and data-collection procedures, limiting its interpretability. We therefore map phenotypes to clinically meaningful categories aligned with physiological systems, following ICD-10 codes~\citep{Who2005-cp}. Specifically, we define a taxonomy of 21 groups, combining 16 ICD-10 code-inspired categories with 5 additional categories capturing non-disease dimensions of the UKB data, such as lifestyle and socioeconomic factors. We started from the ICD-10 chapters represented among the UKB phenotypes. To obtain categories of comparable granularity, we split chapters that grouped clinically distinct phenotypes or contained disproportionately many of them. 'Mental, behavioural and neurodevelopmental disorders' was split into 'Cognitive' and 'Neurological/Psychiatric', and 'Diseases of the blood and blood-forming organs and certain disorders involving the immune mechanism' was split into 'Hematological' and 'Immune'. We also added 3 categories not adequately represented by any single ICD-10 category: 'Renal/Urological', 'Reproductive/Developmental', and 'Anthropometry'. Together these give 16 physiological groups. Finally, we added 5 groups for non-diagnostic variables: 'Diet', 'Lifestyle/Behavior', 'Socioeconomic', 'Physical environment', and 'Genetic/Family history'. We assigned each of the GBE phenotypes~\cite{McInnes2019} to exactly one group using OpenAI's \texttt{gpt-5.4-mini-2026-03-17}, accessed through the Chat Completions API. The model received only each phenotype's GBE identifier and name. It did not receive any participant-level data or summary statistics. Phenotypes were sent in batches of 10 with temperature $0$, and the model was asked to return a JSON object mapping each identifier to one of the 21 group names. The authors manually reviewed the phenotype-to-group assignments and did not disagree with any assignment. 
On average, each category contains 162.3 phenotypes, with counts ranging from 14 in \textit{Genetic/Family history} to 948 in \textit{Neurological/Psychiatric}. The complete phenotype-to-group mapping (\texttt{gbe\_id}, \texttt{gbe\_name}, \texttt{category}) is available at \url{https://github.com/AI-sandbox/pm1/blob/main/data/gbe_category_mapping.csv}.

\paragraph{Masking.} For phenotype-related downstream tasks, we select target phenotypes associated with CFPs, including macular degeneration, diabetic eye disease, glaucoma, cataract, heart failure, ischaemic stroke, myocardial infarction, dementia, and Alzheimer’s disease. In predictive settings such as phenotype prediction, to prevent label leakage, we define conservative masking maps for the target phenotypes. Specifically, for each target phenotype, we mask (i) the target phenotype itself and (ii) a curated set of directly related phenotype fields, including alternative codings of the same diagnosis, age at diagnosis, and closely related ocular or systemic conditions. The definition of these related-phenotype masks is provided in Table \ref{tab:phenotype_mask}. 

\subsubsection{Genetic data}\label{supp:geno_data}
With approximately 84.7 million known SNPs~\cite{Auton2015}, modeling genetic predisposition to disease remains computationally expensive, even at the resolution of microarray data, which has largely precluded genome-wide applications of deep learning. To address this challenge while preserving interpretability, we adopt a pathway-centric representation grounded in the stratagenic model of complex traits, which posits that disease risk is largely determined by variants within functionally relevant biological pathways for a given trait~\citep{GarcaGonzlez2026}. 

To select pathways relevant to the ocular and systemic traits that are the subject of this study, we perform a gene-set analysis, which tests whether genetic association signals are enriched among genes in predefined sets, such as biological pathways that group genes participating in shared cellular or physiological processes. On our training split, using \textit{PascalX}~\citep{Krefl2023}, we identified 298 unique pathways significantly associated ($p \leq 0.01$)\footnote{We do not apply multiple testing correction due to limited statistical power of the association test arising from small case counts, which would result in few or no pathways reaching significance. This choice increases the risk of false positives.} with at least one of the nine traits under examination ($\sim 40.8$ pathways per target phenotype on average). The complete mapping of pathways to associated traits can be found at \url{https://github.com/AI-sandbox/pm1/blob/main/data/pathways_to_traits.tsv}. These 298 pathways span a total of 3{,}585 unique genes, corresponding to 183{,}034 variants, representing 27.8\% of the 658{,}720 autosomal SNPs in the UK Biobank. On average, each gene is assigned 51.1 SNPs using a $\pm 50$kb window around gene annotations obtained from \textit{biomaRt} (in GRCh37) ~\citep{biomart} to capture nearby regulatory elements. To batch SNP sequences into tensors and reduce computational requirements, we truncate genes with more than 128 variants by retaining the 128 variants closest to the center of the gene. The 128-SNP limit exceeds the upper fence of the per-gene SNP-count distribution ($Q_3 + 1.5\times\mathrm{IQR} = 102.5$), retaining all mapped SNPs for 3{,}401 genes and truncating only 184 genes. 

To evaluate the trade-off between predictive performance and computational efficiency through pathway selection and per-gene truncation, we evaluated \textit{snpnet}~\citep{snpnet} on our nine target phenotypes (Table \ref{tab:phenotype_mask}) using (i) all 658{,}720 SNPs, SNPs mapped to the selected pathways with (ii) a limit of 256 SNPs per gene, and the same pathway representation with (iii) a limit of 128 SNPs per gene. The corresponding average AUCs across all traits were 0.599, 0.591, and 0.589, suggesting that pathway selection and the 128-SNP limit together reduced average AUC by only 0.010, or 1.67\% relative to the full-SNP baseline, while reducing the candidate variant set to 27.8\% of its original size before truncation.

\subsubsection{Imaging data}
The UK Biobank Eye Imaging Study~\citep{ukbimaging} includes 211,416 CFPs from UKB participants, corresponding to 69,600 individuals, and captures a range of retinal conditions such as diabetic retinopathy, age-related macular degeneration, glaucoma, and cataract. To increase the amount of imaging data available for training the diffusion model, we additionally incorporate samples from the EyePACS repository~\citep{eyepacs}, which provides 88{,}702 retinal images. 
We treat images from the left and right eye as separate inputs, which also accommodates cases where only a single eye is available. To further partition the images, we leverage the architecture of our image encoder to partition each eye into finer-grained patches, as described in Section~\ref{subsec:data}.

\begin{figure}[h]
    \centering
    \begin{subfigure}[b]{0.193\textwidth}
        \centering
        \includegraphics[height=20mm]{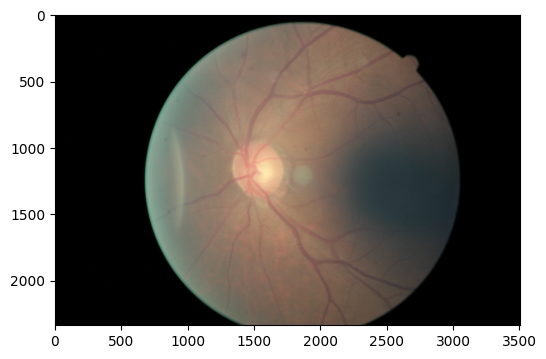}
        \caption{Original.}
    \end{subfigure}
    \hfill
    \begin{subfigure}[b]{0.193\textwidth}
        \centering
        \includegraphics[height=20mm]{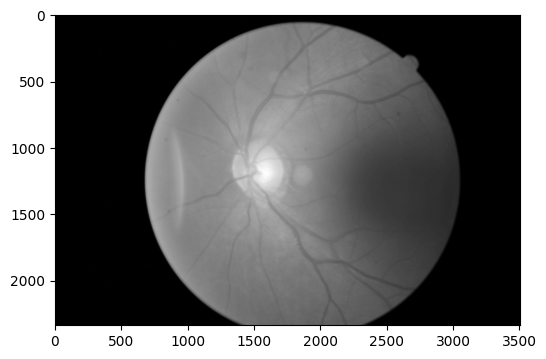}
        \caption{Gray + Blur.}
    \end{subfigure}
    \hfill
    \begin{subfigure}[b]{0.193\textwidth}
        \centering
        \includegraphics[height=20mm]{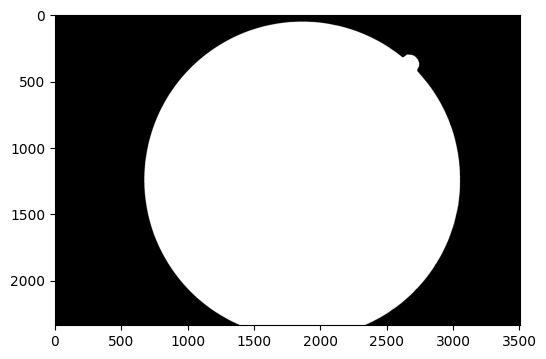}
        \caption{Threshold.}
    \end{subfigure}
    \hfill
    \begin{subfigure}[b]{0.193\textwidth}
        \centering
        \includegraphics[height=20mm]{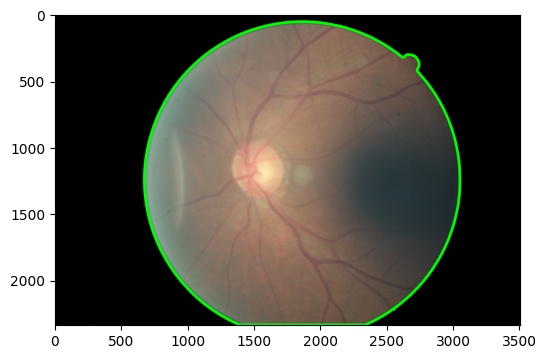}
        \caption{Contour.}
    \end{subfigure}
    \hfill
    \begin{subfigure}[b]{0.193\textwidth}
        \centering
        \includegraphics[height=20mm]{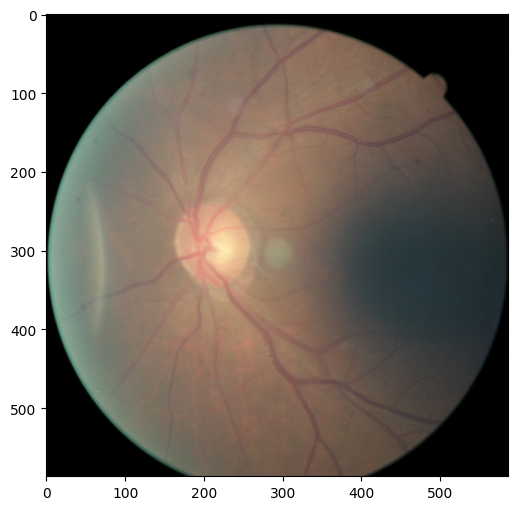}
        \caption{Crop + Resize.}
    \end{subfigure}
    \vspace{5mm}
    \caption{\textbf{Demonstration of the image preprocessing pipeline}. The pipeline is applied to the CFP image of the left retina of sample 498 in the EyePACS dataset \citep{kaggle,eyepacs}.}
    \label{fig:image_preprocessing_pipeline}
\end{figure}

The image preprocessing sequence (Figure \ref{fig:image_preprocessing_pipeline}) isolates and standardizes the retinal region in the CFPs. Initially, each image is loaded and converted to a grayscale representation. To mitigate noise, a Gaussian blur is subsequently applied. This blurred grayscale image is then binarized using a thresholding technique: pixel intensity values exceeding 20 (on a 0-255 scale) are set to white, while all other pixels are set to black, thereby creating a binary mask. Contours are identified within this mask utilizing the \texttt{findContours} function from the OpenCV library \citep{opencv}. The contour encompassing the largest area is heuristically considered to be the retina. Following the identification of the retinal contour, its bounding box is determined, and from this, the center of the retina is computed. The dimensions for cropping are then established by taking the maximum of the bounding box's width and height, and incorporating an additional 5-pixel margin on each side.

The original color image is then cropped according to these calculated dimensions, carefully ensuring that the cropped area is contained within the original image boundaries and that the retina is positioned centrally. As a final step in this phase, the cropped image is resized to a target resolution of 587$\times$587 pixels and stored in PNG format.

An incidental outcome of this preprocessing methodology was the automatic exclusion of certain images. Specifically, if no contour could be detected, the image was omitted from further processing. Manual examination of these discarded images revealed them to be entirely black, rendering their exclusion advantageous for the subsequent analysis. 

Subsequent to these initial preprocessing steps, and prior to their input into the machine learning models, the images undergo further transformations facilitated by the torchvision library \citep{pytorch}. These transformations consist of resizing the images to a more compact resolution, converting them into PyTorch tensor format, and normalizing their pixel values. This normalization, which adjusts pixel values to achieve a zero mean and unit variance, is a common practice that typically enhances the stability and convergence rate of model training.

\subsection{Data Split}
We adopt a fixed 80/10/10 split of our 337{,}129 samples of White British ancestry for training, validation, and testing, using a random seed of 42. This split is applied to the outer join of all available samples across modalities. For training the modality-specific encoders, we use the same global split. This strategy ensures alignment between modality-specific and fusion training while preventing data leakage across evaluation stages. Table \ref{tab:data_splits1} outlines data availability of genotype (G), image (I), and phenotype (P) data across training, validation, and test splits. Tables \ref{tab:data_splits2} and \ref{tab:data_splits3} show summary statistics including sample counts and missingness for each of the target phenotypes.

\begin{table}[!ht]
\caption{Modality missingness per data split.}
\label{tab:data_splits1}
\centering
\renewcommand{\arraystretch}{1.15}
\resizebox{\textwidth}{!}{%
\begin{tabular}{l l l l l}
\toprule
\textbf{Split} &
\textbf{$n_{\text{samples}}$ (\% of total)} &
\textbf{$n_{\text{geno}}$ (missing)} &
\textbf{$n_\text{pheno}$ (missing\textsuperscript{**})} &
\textbf{$n_\text{img}$\textsuperscript{*} (missing left, missing right)} \\
\midrule
Train &
269{,}826 (80\%) &
269{,}826 (0) &
269{,}826 (0) &
37{,}239 (\textcolor{blue}{left}: 235{,}553, \textcolor{red}{right}: 234{,}990) \\
Val &
33{,}654 (10\%) &
33{,}654 (0) &
33{,}654 (0) &
4{,}603 (\textcolor{blue}{left}: 29{,}421, \textcolor{red}{right}: 29{,}354) \\
Test &
33{,}649 (10\%) &
33{,}649 (0) &
33{,}649 (0) &
4{,}685 (\textcolor{blue}{left}: 29{,}339, \textcolor{red}{right}: 29{,}241) \\
\midrule
SUM &
337{,}129 (100\%) & & & \\
\bottomrule
\end{tabular}%
}
\vspace{0.5ex}
\begin{minipage}{\textwidth}\footnotesize
\textsuperscript{*}\,Number of samples for which at least one retina scan is available.\\
\textsuperscript{**}\,Number of samples for which no phenotype data are available across all phenotypes.
\end{minipage}
\end{table}

\section{Model specifications}

This section provides a detailed description of the model architecture, training protocol, and hyperparameter choices for PM1’s modality-specific encoders and decoders, and the transformer-based fusion network, as used throughout our experiments.

\subsection{Phenotype encoder}

We design the phenotype encoder as a denoising auto-encoder with 5 fully-connected layers on the encoder side and a symmetric decoder. 
Layer widths decrease linearly from the number of phenotypes in the group to the bottleneck dimension through 5 linear layers with LeakyReLU activations with $\alpha=0.01$. 
Model parameters are optimized with stochastic gradient descent (SGD) and gradient norms are clipped to $10$. 
Training runs on a single NVIDIA A5500 (24 GB) GPU with early stopping after 50 epochs without improvement in validation loss, which corresponds to roughly 24-hour wall-clock time.  
During training, every input row is corrupted with copy-masking with probability $0.3$, where the observed/missing pattern of a randomly chosen donor row from the training set is applied and the newly masked entries are set to zero. During evaluation for a given target phenotype, the column corresponding to that phenotype and all other phenotypes that are directly related are fully masked.

Hyperparameters were selected via Hyperband~\citep{li2018hyperband} with up to 150 trials minimizing validation loss. 
The search space comprised: learning rate $\in[10^{-3},10^{-1}]$ (log-uniform), batch size $\in\{512,1024,2048\}$, depth $\in\{4,\dots,9\}$, and momentum $\in\{0.8,0.9,0.95\}$. 
The best configuration ($\text{learning rate}=4.78\times10^{-2}\text{, batch size}=512\text{, depth}=5\text{, and momentum}=0.8$) was adopted for all results reported in the paper.

\subsection{Genotype encoder} 

Given a tensor $\mathbf{X}_{\text{snp}} \in \{0,1,2\}^{N \times G \times S}$, representing allele dosages for $N$ individuals and $G=3{,}585$ genes with up to $S=128$ SNPs per gene, SNP dosages are one-hot encoded over four classes $\{0,1,2,\text{missing}\}$ and projected to $d_\text{snp}=128$ dimensions. For each SNP, we add a positional embedding based on its relative distance to the gene center, yielding $\mathbf{z}_{\text{snp}} = \mathbf{z}_{\text{dos}} + \mathbf{z}_{\text{pos}} \in \mathbb{R}^{N \times G \times S \times d_\text{snp}}$. Using multi-head attention-pooling layers~\citep{SetTransformer}, SNP embeddings are hierarchically aggregated into gene and pathway representations. Given the mapping from source level $X$ to target level $Y$, $\mathbf{A}_{X \to Y} \in \{0,1\}^{d_Y \times d_X}$, where $X,Y \in \{\text{snp}, \text{gene}, \text{pathway}\}$ index levels of the biological hierarchy, we aggregate representations as $\mathbf{z}_Y = \mathbf{a}_{X \to Y}\mathbf{z}_X$, with attention weights derived from masked cross-attention:

\begin{equation} \label{eq:geno_attn}
\textbf{a}_{X \to Y}(\textbf{z}_X, \textbf{q}_Y, \mathbf{A}_{X \to Y})
= \mathrm{softmax}\left(
\frac{\textbf{q}_Y \textbf{W}_Q (\textbf{z}_X \textbf{W}_K)^\top}{\sqrt{d_h}} + \log \mathbf{A}_{X \to Y}
\right).
\end{equation}

Invalid biological connections are masked through $\mathbf{A}_{X \to Y}$. Each MAP block follows a transformer-style architecture~\citep{vaswani2017attention}, consisting of a multi-head cross-attention layer followed by an MLP, both equipped with residual connections and LayerNorm~\citep{LN}. The encoder applies these blocks hierarchically to aggregate SNP embeddings into gene and pathway representations ($\mathbf{z}_{\text{snp}}\rightarrow \mathbf{z}_{\text{gene}}\rightarrow \mathbf{z}_{\text{pway}}$), while the decoder mirrors this structure in reverse to reconstruct SNP-level allele dosages. An overview of the architecture can be found in Figure~\ref{supfig:genoarch}.

We train the model as a supervised autoencoder~\citep{SupAE}, combining SNP reconstruction with auxiliary phenotype prediction losses. For genotype reconstruction, we adopt an ordinal regression formulation~\citep{Agresti2010} that explicitly models the ordered structure of allele dosages $\{0,1,2\}$. In contrast to MSE, which models labels as continuous and equidistant, and cross-entropy, which treats labels as unordered classes, this formulation models the cumulative distribution of a discrete variable, thereby preserving the ordinal structure of allele dosages. Concretely, the decoder outputs two threshold logits $\theta_1$ and $\theta_2$ per SNP, from which allele dosage reconstructions $\hat{X}_\text{snp}$ are derived via cumulative probabilities $P(Y \geq 1) = \sigma(\theta_1)$ and $P(Y \geq 2) = \sigma(\tilde{\theta}_2)$, where $\tilde{\theta}_2 = \theta_1 - \mathrm{softplus}(\theta_2)$ enforces the ordering constraint $\theta_1 \geq \tilde{\theta}_2$ and yields a valid cumulative distribution. The reconstruction loss $\mathcal{L}_{\mathrm{ord}}$ is then given by the negative log-likelihood of the observed allele dosage under this distribution.

We further introduce an auxiliary supervised phenotype prediction loss that encourages the pathway latent representation to capture genetic variation that is most informative for predicting genetic risk for selected traits. While a reconstruction loss assigns equal importance to all SNPs, many relevant downstream tasks depend on accurate representation of trait-associated risk alleles. For each phenotype described in Table~\ref{tab:phenotype_mask}, embeddings from associated pathways (gene-set analysis $p\leq0.01$) are pooled using an attention-pooling head and passed through a linear prediction layer to compute an auxiliary phenotype prediction loss.

For training the genotype encoder, we use AdamW ($\beta=[0.9,0.999]$, lr $=10^{-4}$, wd $=10^{-4}$) with cosine annealing over a maximum of 200 epochs. To stabilize optimization, the auxiliary supervision weight $\lambda$ is linearly increased from $0$ to $0.1$ during the first 20 epochs, allowing the autoencoder to first learn stable genomic reconstructions before incorporating phenotype supervision. Phenotype prediction heads are trained with a reduced learning rate and increased weight decay relative to the encoder backbone to mitigate overfitting. Mixed-precision training, gradient clipping, and early stopping based on validation loss are applied throughout training.

\subsection{Image encoder}

PM1's retinal image encoder is adapted from the pre-trained RETFound model \citep{retfound}. This encoder is a ViT \citep{dosovitskiy2020image}, specifically configured to process inputs at a resolution of 224x224 pixels, utilizing a patch size of 16x16 pixels. Architecturally, it comprises 24 Transformer blocks, each with an embedding dimension of 1024. The pre-training regimen for this encoder involved an initial phase on natural images sourced from the ImageNet-1k dataset \citep{imagenet1k}. This was subsequently followed by continued training on an extensive collection of 904,170 CFP retinal images via masked image modeling \citep{vitmae}. The majority of these retinal images were drawn from the proprietary Moorfields Diabetic Image Dataset (MEH-MIDAS), as detailed in the RETFound publication \citep{retfound}. The specific pre-trained checkpoint leveraged in PM1 was acquired from the HuggingFace Hub, corresponding to the repository ID \texttt{YukunZhou/RETFound\_mae\_natureCFP}.

We adapt the RETFound image encoder (checkpoint \texttt{RETFound\_mae\_natureCFP.pth}) to UKB fundus images by inserting LoRA adapters \citep{hu2021lora} (rank $r{=}8$, $\alpha{=}16$, dropout $0.1$) into the self-attention projections (\texttt{qkv}) and the output projection (\texttt{proj}) in all ViT blocks with the PEFT \citep{peft} library. Base weights remain frozen; only LoRA parameters are trainable. We train for $10$ epochs on the UKB training split (inputs $224{\times}224$, ImageNet normalization), using AdamW (learning rate $1\times 10^{-4}$) and batch size $256$ with the original masked-autoencoding reconstruction loss with mask ratio $0.75$ and without any labels. After training, we merge the adapters into the encoder weights. The adapted encoder produces left/right tokens $z^{(I_L)}$, $z^{(I_R)}$ consumed by the fusion transformer.

To reconstruct fundus images from the fused representations, PM1 uses a transformer image decoder in place of RETFound's original MAE decoder. The decoder groups the image representations by eye and projects each token to its hidden dimension through a linear layer. When there is a single token per eye, the projected representation is repeated across the output patch grid and, when multiple tokens are available, they are arranged into a square spatial grid and resized by bilinear interpolation. For an image of height $H$ and width $W$, with patches of size $P \times P$, this produces $(H/P) \times (W/P)$ patch representations. Learned positional embeddings encode patch locations, and these representations are then passed through a series of transformer encoder layers. Each layer contains multi-head self-attention and a feed-forward network with GELU activation \cite{gelu}, pre-layer normalization, and residual connections. Self-attention allows information to be shared across patch locations before pixel prediction. A final layer normalization and linear prediction head map each patch token to $3P^2$ RGB values. The image reconstruction objective combines three loss terms: a Charbonnier loss for pixel fidelity, a multiscale $L_1$ loss for agreement across different spatial scales, and an SSIM loss for structural consistency and contrast. Their default weights are 1, 0.5, and 0.2, respectively. The Charbonnier term is a smooth approximation to the pixelwise $L_1$ loss, i.e., it averages the square root of the squared reconstruction error plus $\varepsilon^2$, with $\varepsilon=10^{-3}$, over the selected pixels and RGB channels.  The multiscale $L_1$ term compares reconstructed and target images at their original resolution and after average pooling by factors of 2, 4, and 8. Finally, the SSIM loss is defined as one minus SSIM, computed with an $11 \times 11$ Gaussian window and a standard deviation of 1.5.

\subsection{PM1}

\paragraph{Architecture.} The modality-specific encoders represent the input data as a sequence of frozen, pretrained token embeddings: 298 genotype pathway tokens ($d_{\text{emb,geno}}=128$), 21 phenotype category tokens ($d_{\text{emb,pheno}}=64$), and 32 retinal tile tokens ($d_{\text{emb,img}}=1024$; $4 \times 4$ tiles per eye). Tokens from each modality are mapped to the model dimension ($d_{\text{model}}=256$) by a modality-specific bias-free linear input adapter. The tokens are then concatenated with a learned \texttt{CLS} token, and learned absolute positional embeddings and modality-type embeddings are added. The sequence is processed by a 32-layer pre-norm transformer encoder (8 attention heads, feed-forward dimension 1,024, ReLU, dropout 0.1). After passing through the transformer, each modality's output tokens are layer-normalized and projected back to that modality's embedding dimension by a bias-free linear output adapter, then passed to modality-specific decoders. The modality-specific decoders are initialized from the decoder checkpoints obtained during modality-specific encoder-decoder training.

\paragraph{Pre-training.} During pre-training, we used both a reconstruction and a contrastive loss. First, tokens for which data are missing are replaced by a learned \texttt{[MISSING]} embedding and excluded from attention through the key-padding mask. Tokens selected for reconstruction are replaced by a learned \texttt{[MASK]} embedding. During pre-training, dropout ($p = 0.1$) was applied to the projected input tokens. Masked tokens were sampled independently per token with probability $p_{\text{mask}}=0.5$ in every modality. Missing tokens are never loss masked. We compute the reconstruction loss individually for each modality:  

\begin{enumerate}
    \item Phenotype: Binary cross-entropy loss for binary traits and a mean squared error loss for continuous traits over the non-missing values in a given phenotype token.  Continuous targets are residualized with respect to covariates, while covariate-only predictions in log-space are added as fixed offsets to the model’s logits for binary traits. Binary losses use class weights equal to the square root of the control-to-case ratio, capped at 25. Phenotype losses are averaged across categories with at least one observation.
    \item Genotype: Class-weighted ordinal cross-entropy loss on the allele dosages, averaged across all SNPs.
    \item Image: Reconstruction loss on the masked tiles of each available eye, based on SSIM~\citep{ZhouWang2004}.
\end{enumerate}
The three reconstruction losses are combined with weights of 5.0 (phenotype), 1.0 (image), and 0.5 (genotype), normalized by the sum of the weights. This reconstruction objective is added to the contrastive loss (Equation \ref{eq:sigLIP}) with weight $\lambda = 1$. Following \citep{sigLIP}, the learnable logit scale is parameterized as $\tau = \exp(\tau')$, with $\tau'$ initialized to $\tau'=\log 10$ and the learnable bias initialized to $b = -10$. 

We optimize with AdamW using learning rates of $10^{-4}$ for the transformer encoder and $5 \times 10^{-6}$ for the decoders, a weight decay of $10^{-5}$, gradient clipping at a norm of 2.0, and mixed-precision training. The learning rate follows a 10-epoch linear warmup followed by cosine decay. The effective batch size is 64 (32 per GPU on two NVIDIA A100 GPUs), expanded with the contrastive subset views. Pre-training employs early stopping on a held-out validation set.

\paragraph{Fine-tuning.} PM1 can be fine-tuned on any of its input modalities. For genotype and image modalities, the target modality is masked and reconstructed by its pretrained decoder. For phenotype targets, because phenotype tokens encode a cluster of traits, a dedicated prediction head consisting of a LayerNorm followed by a linear layer ($256 \rightarrow 1$) is attached to the output of the phenotype category token that contains the target trait. To prevent label leakage, the target trait and 'leakage traits' (as per Table \ref{tab:phenotype_mask}) are treated as missing when the phenotype input embeddings are computed, while the remaining traits in its category and all other phenotype categories stay visible. The head is trained with a class-weighted binary cross-entropy loss whose logit is offset by the logit of a covariate-only model’s prediction, so that the network learns the residual risk beyond the covariates. To make the model robust to missing modalities, each modality is masked as a whole with a single Bernoulli draw per individual, with the masking probability tuned per trait between 0.1 and 0.6. Missing tokens are handled as in pre-training, and only individuals with an observed label contribute to the loss. We optimize with AdamW (learning rate $5 \times 10^{-5}$, weight decay $10^{-5}$) using the same warmup–cosine schedule and a batch size of 256. We apply early stopping based on validation AUROC computed with all modalities visible, with a patience of 6 epochs.

\subsection{Diffusion model}

The diffusion model employed for retinal image synthesis, as explored in Section \ref{downstream}, implements the Denoising Diffusion Implicit Models (DDIM) scheduler \citep{ddim} for the diffusion process, incorporating the specific modifications detailed in \citep{ddim_flaw}, and the denoising process is based on a conditional U-Net architecture \citep{unet}, drawing inspiration from previous works \citep{sd}.  We utilize 1000 diffusion steps during training and 50 denoising steps during inference.

\begin{figure}[h]
    \centering
    \includegraphics[width=\linewidth]{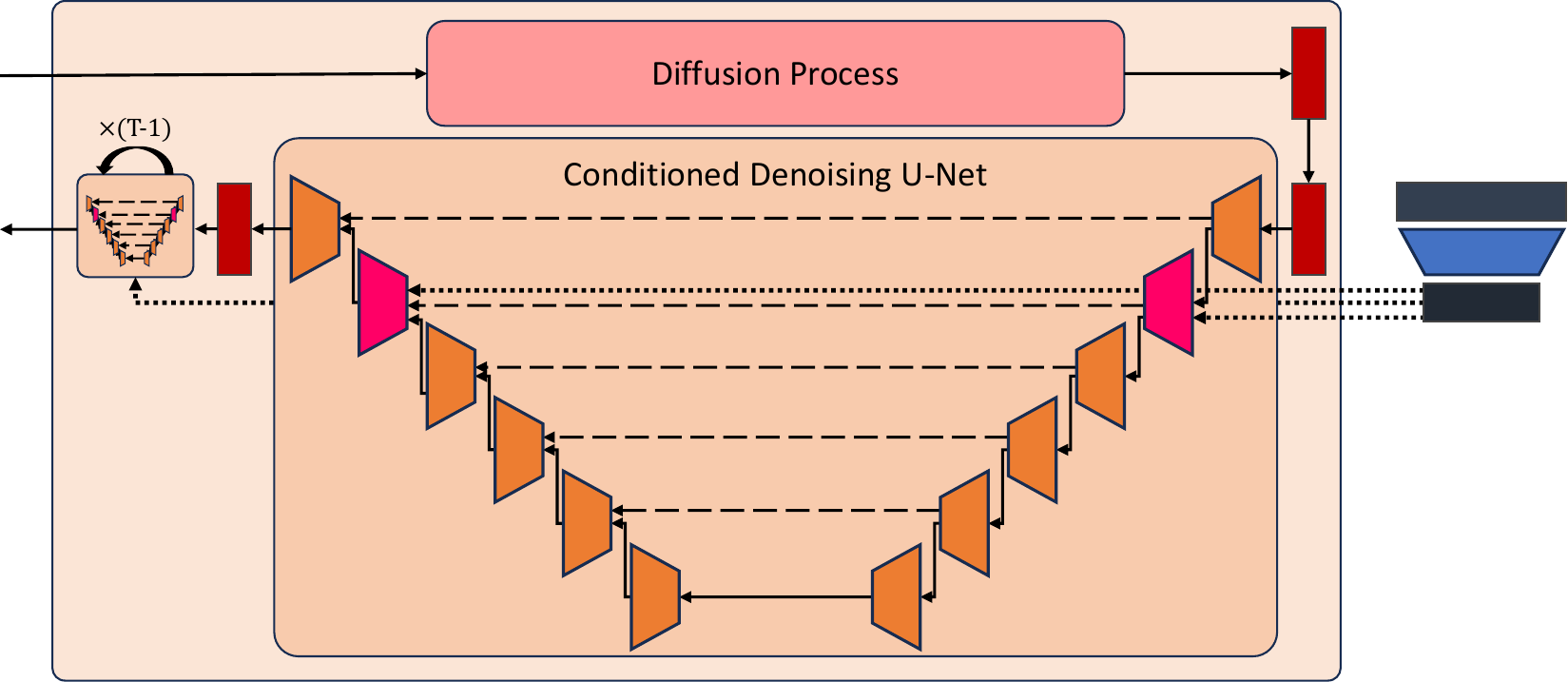}
    \caption{\textbf{Overview diagram of the diffusion component architecture}.  The model is composed of a forward diffusion process (DDIM \citep{ddim}), and a conditioned denoising U-Net \citep{unet} which is applied for $T$ timesteps to reverse the diffusion process. The trapezoids shrinking from right to left are downsampling blocks, and the ones growing are upsampling blocks. The pink ones, additionally, incorporate cross-attention \citep{vaswani2017attention} between the hidden states of the model and the embedding of the condition. The dashed lines represent skip connections, and the dotted lines the conditioning with the embedding. A linear layer (in blue on the right) is used to obtain the embedding used for conditioning.}
    \label{fig:diffusion-model}
\end{figure}

Our implementation of the U-Net \citep{unet} consists of six downsampling blocks and six symmetrically structured upsampling blocks. Skip connections are utilized to concatenate feature channels from the contracting path to the corresponding layers in the expanding path. The sequence of feature channels produced at the output of these blocks is 128, 128, 256, 256, 512, and 512, respectively (these are visually distinguished as orange or magenta in Supplementary Fig.~\ref{fig:diffusion-model}). The model is designed to process 3-channel RGB 224x224 images. Except for the second downsampling block, each such block comprises a convolutional layer with a stride of 2 (to achieve spatial dimension reduction), which is then followed by two ResNet blocks \citep{he2016deep} incorporating SiLU activation functions \citep{gelu}.

To enable conditional image generation, the U-Net architecture integrates cross-attention layers (highlighted in magenta in Supplementary Fig.~\ref{fig:diffusion-model}). These layers attend to key and value projections derived from the embeddings generated by PM1's fusion model. This mechanism effectively conditions the image synthesis process on the integrated multimodal representations. The fusion embeddings are projected to a dimensionality of 768, matching that of the attention keys and values, through a linear layer (indicated in blue on the right of Supplementary Fig.~\ref{fig:diffusion-model}) which also utilizes a SiLU activation function \citep{gelu}. To guide the diffusion process via these embeddings, we employ classifier-free guidance \citep{classifierfree}.

The model parameters were optimized using the AdamW optimizer \citep{adamw} for a total of 100 epochs. The learning rate was managed by a cosine annealing schedule coupled with a linear warmup phase \citep{cosine_scheduler}. To ensure numerical stability and prevent issues like exploding gradients, gradient clipping with a maximum norm of 1 was applied, and gradient accumulation was performed over 10 steps. Furthermore, following practices from models such as Stable Diffusion XL \citep{sdxl}, an Exponential Moving Average (EMA) of the model weights is maintained \citep{ema1,ema2}. To optimize computational performance, the diffusion model's attention mechanisms leverage the FlashAttention-2 algorithm \citep{flashattention2}, implemented via the xFormers library \citep{xformers}. To further mitigate memory demands during the training of the diffusion model, mixed-precision training with \texttt{bf16} is used. 

The diffusion model was trained using data parallelism distributed across 4 NVIDIA A100 GPUs, which provided a cumulative total of 320 GB of GPU memory.

\subsection{Computational requirements}

Approximate wall-clock times and hardware configurations used for training PM1 are summarized in Table \ref{tab:compute}.

\begin{table}[h]
\centering
\caption{Hardware and wall-clock training time for each PM1 training stage. Fine-tuning times are per phenotype.}
\label{tab:compute}
\begin{tabular}{lcr}
\hline
Training stage & GPUs & Wall-clock hours \\
\hline
Genotype encoder & $1\times$ A100 & 22.3 \\
Phenotype encoder & $1\times$ A5500 & 24.0 \\
Image-encoder adaptation & $1\times$ A100 & 3.8 \\
Image decoder & $1\times$ A100 & 12.3 \\
Fusion-model pre-training & $2\times$ A100 & 37.3 \\
Fine-tuning per phenotype & $1\times$ A100 & 3.6 \\
Diffusion model & $4\times$ A100 & 38.0 \\
\hline
\end{tabular}
\end{table}

Total pre-training cost was approximately 123.5 A100-equivalent GPU-hours (RTX A5500 hours converted at the ratio of the GPUs' peak dense FP16 Tensor Core throughput: 136.4 vs.\ 312 TFLOPS $\approx$ 0.44). Fine-tuning required an average of 3.6 A100 GPU-hours per phenotype, totaling 32.4 GPU-hours for the nine target phenotypes. Diffusion training required an additional 152 A100 GPU-hours, bringing the total downstream training cost to 184.4 A100-equivalent GPU-hours.

\section{Benchmarking}

\subsection{Phenotype prediction baselines}
The general machine learning baselines were trained on the same modality-specific embeddings supplied to the PM1 transformer backbone. The specialized baselines, snpnet, MedGemma and ContIG, were evaluated on raw inputs as described below. For unimodal baselines, all token-level embeddings are concatenated and fed into the corresponding baseline model. For multimodal baselines, model inputs are obtained by concatenating token-level embeddings for all tokens across all input modalities. Evaluated baseline models included linear classifiers, $\ell_1$-regularized linear models~\citep{lasso}, gradient-boosted decision trees (XGBoost)~\citep{chen2016xgboost}, multilayer perceptrons (MLPs), and convolutional neural networks (CNNs). MLP baselines consisted of a two-layer architecture $(d \rightarrow d/2 \rightarrow 1)$ with a ReLU activation. The CNN model arranges the 32 retinal embeddings into two $4\times4$ eye grids and applies two $3\times3$ convolutional layers followed by global average pooling and a linear output layer.

\subsection{Target phenotypes}

Table \ref{tab:phenotype_mask} shows a taxonomy of target phenotypes including their corresponding related phenotypes that were masked during prediction to prevent label leakage. Each row shows the target phenotype, a brief description, and the set of semantically or clinically related traits that were excluded from the input.

\paragraph{Leakage scan and iterative curation.} In addition to masking obvious synonyms (e.g., alternative UKB codings, diagnosis age, and closely related diagnostic entries), we performed an automated leakage scan for each prediction target by ranking all phenotype inputs using (i) univariate association measures (correlation, AUC for binary targets, and mutual information) and (ii) sparse linear models ($\ell_1$-regularized logistic regression for binary targets and ridge regression for continuous targets). We then manually reviewed the highest-scoring fields and iteratively expanded the per-target masked lists, reducing the risk that phenotype-prediction performance is driven by near-duplicate labels.

\begin{table}[!ht]
  \caption{Taxonomy of target phenotypes including their corresponding related phenotypes that were masked during prediction to prevent label leakage. Phenotype names follow the Global Biobank Engine~\citep{McInnes2019}. AD: algorithmically defined outcome. TTE: time-to-event phenotype derived from the UK Biobank first-occurrence fields.}
  \label{tab:phenotype_mask}
  \centering
  \scriptsize
  \setlength{\tabcolsep}{4pt}
  \renewcommand{\arraystretch}{1.15}
  \resizebox{\textwidth}{!}{
  \begin{tabular}{p{3cm}p{5cm}p{8cm}}
    \toprule
    \textbf{Target Phenotype} & \textbf{Description} & \textbf{Masked Phenotypes} \\
    \midrule
    Macular degeneration & A progressive eye disease that causes vision loss in the center of the visual field. & 
    Macular degeneration; Which eye(s) affected by macular degeneration (Right eye); Which eye(s) affected by macular degeneration (Left eye); Eye problems/disorders Macular degeneration; Age macular degeneration diagnosed; TTE other retinal disorders; Other eye problems; retinal problem \\
    \midrule
    Diabetic eye disease & Eye damage resulting from diabetes, including retinopathy and macular edema. & 
    Diabetic eye disease; Which eye(s) affected by diabetes-related eye disease (Right eye); Which eye(s) affected by diabetes-related eye disease (Left eye); Eye problems/disorders Diabetic eye disease; Age when diabetes-related eye disease diagnosed; TTE other retinal disorders; Other eye problems; retinal problem; TTE retinal disorders in diseases classified elsewhere; Diabetes diagnosed by doctor \\
    \midrule
    Eye problems/disorders\newline Glaucoma & A group of eye conditions that damage the optic nerve, often due to high intraocular pressure. & 
    Glaucoma; Eye problems/disorders Glaucoma; Ever had surgery for glaucoma or high eye pressure; Ever had laser treatment for glaucoma or high eye pressure; Which eye(s) affected by glaucoma (Right eye); Which eye(s) affected by glaucoma (Left eye); TTE glaucoma; Age glaucoma diagnosed; TTE other retinal disorders; Other eye problems; retinal problem; eye infection; Diabetic eye disease \\
    \midrule
    Eye problems/disorders\newline Cataract & Clouding of the lens in the eye leading to a decrease in vision. & 
    Cataract; Eye problems/disorders Cataract; Ever had cataract surgery; Which eye(s) are affected by cataract (Right eye); Which eye(s) are affected by cataract (Left eye); TTE senile cataract; TTE other cataract; Age cataract diagnosed; TTE other retinal disorders; Other eye problems; retinal problem; TTE congenital lens malformations; Ever had eye surgery; Ever had refractive laser eye surgery; Ever had laser treatment for glaucoma or high eye pressure \\
    \midrule
    Heart failure & A chronic condition where the heart doesn't pump blood as well as it should. & 
    Heart failure; TTE pulmonary oedema; TTE heart failure; TTE chronic ischaemic heart disease \\
    \midrule
    AD ischaemic stroke & A type of stroke caused by an obstruction within a blood vessel supplying blood to the brain. & 
    AD ischaemic stroke; stroke; transient ischaemic attack (TIA); TTE transient cerebral ischaemic attacks and related syndromes; TTE cerebral infarction; TTE occlusion and stenosis of precerebral arteries, not resulting in cerebral infarction; TTE stroke, not specified as haemorrhage or infarction; TTE other cerebrovascular diseases; TTE sequelae of cerebrovascular disease; TTE vascular syndromes of brain in cerebrovascular diseases; TTE intracerebral haemorrhage; Age stroke diagnosed; AD stroke; AD subarachnoid haemorrhage; AD intracerebral haemorrhage; Vascular/heart problems diagnosed by doctor Stroke \\
    \midrule
    Heart attack & Also known as myocardial infarction, occurs when blood flow to the heart is blocked. & 
    Heart attack; AD myocardial infarction; Vascular/heart problems diagnosed by doctor Heart attack; angina; TTE angina pectoris; Vascular/heart problems diagnosed by doctor Angina; TTE acute myocardial infarction; TTE subsequent myocardial infarction; Age heart attack diagnosed; TTE other acute ischaemic heart diseases; TTE chronic ischaemic heart disease; TTE other retinal disorders; Other eye problems; retinal problem; AD NSTEMI; AD STEMI \\
    \midrule
    TTE dementia in Alzheimer's disease & A dementia subtype caused by Alzheimer's disease pathology. & 
    AD alzheimer's disease; Alzheimer's disease/dementia; TTE dementia in alzheimer's disease; TTE alzheimer's disease; AD all cause dementia; TTE other degenerative diseases of nervous system, not elsewhere classified; TTE vascular dementia; TTE unspecified dementia; AD vascular dementia; TTE dementia in other diseases classified elsewhere \\
    \midrule
    Alzheimer's disease & A progressive neurodegenerative disorder and the most common cause of dementia. & 
    AD alzheimer's disease; AD vascular dementia; Alzheimer's disease/dementia; TTE dementia in alzheimer's disease; TTE alzheimer's disease; AD all cause dementia; TTE other degenerative diseases of nervous system, not elsewhere classified; TTE vascular dementia; TTE unspecified dementia; TTE dementia in other diseases classified elsewhere \\
    \bottomrule
  \end{tabular}}
\end{table}

\begin{table}[ht!]
\caption{Ocular target phenotype counts per split shown as case (positive), total (case and control), and missing.}
\label{tab:data_splits2}
\centering
\renewcommand{\arraystretch}{1.2}
\resizebox{\textwidth}{!}{%
\begin{tabular}{l ccc ccc ccc ccc}
\toprule
\textbf{Split} &
\multicolumn{3}{c}{\textbf{Macular degeneration}} &
\multicolumn{3}{c}{\textbf{Diabetic eye}} &
\multicolumn{3}{c}{\textbf{Glaucoma}} &
\multicolumn{3}{c}{\textbf{Cataract}} \\
\cmidrule(lr){2-4} \cmidrule(lr){5-7} \cmidrule(lr){8-10} \cmidrule(lr){11-13}
& Case & Total & Miss & Case & Total & Miss & Case & Total & Miss & Case & Total & Miss  \\
\midrule
train & 283 & 269{,}826 & 0 & 1{,}923 & 88{,}241 & 181{,}585 & 4{,}337 & 90{,}543 & 179{,}283 & 11{,}595 & 96{,}816 & 173{,}010 \\
val   & 42  & 33{,}654   & 0 & 222  & 10{,}934   & 22{,}720 & 539  & 11{,}241   & 22{,}413  & 1{,}425  & 12{,}013   & 21{,}641 \\
test  & 41  & 33{,}649   & 0 & 208  & 11{,}031   & 22{,}618 & 562  & 11{,}356   & 22{,}293  & 1{,}452  & 12{,}146   & 21{,}503 \\
\bottomrule
\end{tabular}%
}
\end{table}

\begin{table}[ht!]
\caption{Systemic target phenotype counts per split shown as case (positive), total (case and control), and missing.}
\label{tab:data_splits3}
\centering
\renewcommand{\arraystretch}{1.2}
\resizebox{\textwidth}{!}{%
\begin{tabular}{l ccc ccc ccc ccc ccc}
\toprule
\textbf{Split} &
\multicolumn{3}{c}{\textbf{Heart failure}} &
\multicolumn{3}{c}{\textbf{Ischaemic stroke}} &
\multicolumn{3}{c}{\textbf{Heart attack}} &
\multicolumn{3}{c}{\textbf{Dementia}} &
\multicolumn{3}{c}{\textbf{Alzheimer's disease}} \\
\cmidrule(lr){2-4}\cmidrule(lr){5-7}\cmidrule(lr){8-10}\cmidrule(lr){11-13}\cmidrule(lr){14-16}
& Case & Total & Miss & Case & Total & Miss & Case & Total & Miss & Case & Total & Miss & Case & Total & Miss \\
\midrule
train & 5{,}041 & 269{,}826 & 0 & 3{,}315 & 269{,}826 & 0 & 11{,}155 & 269{,}826 & 0 & 325 & 269{,}826 & 0 & 542 & 269{,}826 & 0 \\
val   & 625  & 33{,}654  & 0 & 406 & 33{,}654  & 0 & 1{,}404  & 33{,}654  & 0 & 38  & 33{,}654  & 0 & 67 & 33{,}654  & 0 \\
test  & 599  & 33{,}649  & 0 & 406  & 33{,}649  & 0 & 1{,}405  & 33{,}649  & 0 & 41 & 33{,}649  & 0 & 63  & 33{,}649  & 0 \\
\bottomrule
\end{tabular}%
}
\end{table}

\subsection{snpnet} 

Model fitting was performed using the \texttt{snpnet} R package (version~1.0) with the following configuration:  
\texttt{nCores = 16}, \texttt{mem.limit = 256000}. For most phenotypes, we train \texttt{snpnet} until convergence. However, in a subset of cases, setting \texttt{niter}$>$19 led to numerical instability or runtime crashes. We therefore capped \texttt{niter} at~19 in these instances. Predictions were computed using the \texttt{predict\_snpnet()} function. Following the procedure described in the original \texttt{snpnet} paper \cite{snpnet}, we evaluated the genotype-only setting by fitting models on residualized phenotypes while predicting on the original scale. Unless otherwise stated, snpnet is trained on the same restricted variant subset as PM1’s genotype encoder to ensure a fair comparison.

\subsection{MedGemma}

MedGemma~\citep{medgemma} is a checkpoint of the multimodal Gemma 3 \citep{Gemma_Team2025-oq} foundation model fine-tuned for medical applications. Relative to the base Gemma 3 model, MedGemma benefits from continued pre-training on a broad internal medical corpus, including retinal fundus images, dermatology images across 210 skin conditions, histopathology patch-text pairs, and 2D radiology slices \citep{medgemma}. For all experiments, we use the most recent MedGemma 1.5~\citep{sellergren2026medgemma} with 4 billion parameters, which outperforms MedGemma on many downstream tasks such as high-dimensional medical imaging.

For phenotype-to-phenotype prediction (P$\rightarrow$P), we curate a structured natural language prompt from the input phenotypes per sample and apply the same label-leakage mitigation strategy used for PM1 by masking the target trait and a curated set of related phenotypes. The prompt begins with the following role instruction: ``\textit{You are a medical AI assistant. Based on patient health records, does this patient have [target name]? Answer with exactly one word: Yes or No.}'' Then, all observed, non-zero phenotype values are parsed into the query with the format "\texttt{name: value}". To extract a continuous prediction score rather than a hard binary answer, we constrain generation to a single token and extract the logits for the \textit{Yes} and \textit{No} tokens at that position, converting to a probability via softmax over the two logits, yielding $P(\text{Yes}) \in [0,1]$. For the settings involving images in the input (I$\rightarrow$P; P,I$\rightarrow$P), we run a separate inference pass for each available fundus image (left and right eye), prepending the respective image before the text content in the user message, and take the maximum predicted $P(\text{Yes})$ across passes as the final score.

\subsection{ContIG} 

We pretrain ContIG~\citep{taleb2022contig} using the UK Biobank raw SNP data and retinal fundus images. During pre-training, the model maximizes agreement between image and genetic representations using a contrastive loss. For downstream evaluation, we fine-tune the pretrained encoder on the phenotype prediction tasks following~\citep{taleb2022contig}.

\subsection{Confidence intervals and statistical significance}

\paragraph{AUROC confidence intervals.} We report 95\% confidence intervals for all test-set AUROCs in  Table \ref{suptab:pheno_preds} using stratified bootstrapping with 1{,}000 resamples. This keeps the case--control ratio of the test set fixed and prevents resamples that contain only one class. AUROC is recomputed on each resample, and the 2.5th and 97.5th percentiles of the 1{,}000 values give the interval.

\paragraph{Statistical significance.} To test whether PM1 improves significantly over the best competing method for a given phenotype-input combination, we use a two-sided $z$-test on the difference in test AUROC. For each model, we approximate the standard error of its AUC from the width of its 95\% bootstrap confidence interval, $\mathrm{SE} \approx (\mathrm{CI}_{\mathrm{upper}} - \mathrm{CI}_{\mathrm{lower}}) / (2 \times 1.96)$, and compute
\[
z = \frac{\mathrm{AUC}_{\mathrm{PM1}} - \mathrm{AUC}_{\mathrm{best}}}{\sqrt{\mathrm{SE}_{\mathrm{PM1}}^2 + \mathrm{SE}_{\mathrm{best}}^2}} .
\]
An improvement is marked as significant in Figure \ref{fig:pheno_pred_diff} if PM1 achieves the higher AUC and it passes Benjamini–Hochberg correction applied to all 63 comparisons at FDR $< 0.05$. When the paired AUROC estimates are positively correlated, the independence approximation yields a conservative standard error for their difference.

\subsection{Per-model results}

Table \ref{suptab:pheno_preds} shows the complete per-model results.

\begin{sidewaystable}
\centering
\small
\resizebox{\textwidth}{!}{%
\begin{tabular}{clccccccccc}
\toprule
 & Model &
Macular Degeneration &
Diabetic Eye Disease &
Glaucoma &
Cataract &
Heart Failure &
Ischaemic Stroke &
Heart Attack &
Dementia &
Alzheimer's Disease \\
\midrule

\multirow{6}{*}{\rotatebox{90}{\textbf{P$\rightarrow$P}}}
& \textbf{PM1} & \textbf{0.937} [0.913, 0.958] & \textbf{0.980} [0.973, 0.985] & \textbf{0.859} [0.840, 0.875] & \textbf{0.847} [0.836, 0.859] & \textbf{0.958} [0.952, 0.964] & \textbf{0.851} [0.834, 0.869] & \textbf{0.904} [0.896, 0.912] & 0.856 [0.794, 0.905] & 0.845 [0.792, 0.895] \\
& MedGemma 1.5 \citep{sellergren2026medgemma} & 0.546 [0.501, 0.593] & 0.602 [0.547, 0.651] & 0.514 [0.470, 0.548] & 0.537 [0.510, 0.563] & 0.520 [0.462, 0.580] & 0.442 [0.372, 0.519] & 0.566 [0.523, 0.607] & 0.499 [0.170, 0.788] & 0.510 [0.441, 0.562] \\
& XGBoost & 0.833 [0.771, 0.880] & 0.969 [0.961, 0.976] & 0.811 [0.789, 0.833] & 0.769 [0.753, 0.783] & 0.904 [0.891, 0.918] & 0.820 [0.799, 0.841] & 0.848 [0.838, 0.859] & 0.845 [0.790, 0.897] & 0.855 [0.804, 0.895] \\
& MLP & 0.859 [0.810, 0.902] & 0.972 [0.965, 0.978] & 0.821 [0.803, 0.840] & 0.749 [0.734, 0.763] & 0.915 [0.904, 0.926] & 0.821 [0.800, 0.840] & 0.850 [0.840, 0.860] & \textbf{0.878} [0.827, 0.918] & \textbf{0.884} [0.842, 0.921] \\
& Linear & 0.858 [0.790, 0.911] & 0.972 [0.966, 0.978] & 0.802 [0.782, 0.821] & 0.721 [0.706, 0.735] & 0.916 [0.904, 0.927] & 0.812 [0.792, 0.831] & 0.831 [0.821, 0.841] & 0.872 [0.800, 0.930] & 0.881 [0.835, 0.920] \\
& Linear ($\ell_1$) & 0.820 [0.757, 0.873] & 0.970 [0.965, 0.977] & 0.814 [0.797, 0.833] & 0.712 [0.696, 0.725] & 0.921 [0.911, 0.932] & 0.787 [0.765, 0.808] & 0.821 [0.811, 0.831] & 0.755 [0.667, 0.842] & 0.798 [0.740, 0.849] \\

\midrule

\multirow{6}{*}{\rotatebox{90}{\textbf{G$\rightarrow$P}}}
& \textbf{PM1} & \textbf{0.687} [0.605, 0.760] & 0.590 [0.549, 0.630] & \textbf{0.597} [0.575, 0.621] & \textbf{ 0.579} [0.563, 0.595] & \textbf{0.521} [0.490, 0.542] & 0.485 [0.457, 0.514] & 0.544 [0.529, 0.560] & 0.698 [0.605, 0.784] & 0.664 [0.585, 0.738] \\
& snpnet\citep{snpnet} & 0.628 [0.534, 0.715] & \textbf{0.635} [0.594, 0.672] & 0.592 [0.566, 0.619] & 0.506 [0.490, 0.522] & 0.516 [0.493, 0.540] & 0.495 [0.467, 0.523] & \textbf{0.552} [0.537, 0.567] & 0.719 [0.631, 0.797] & 0.674 [0.597, 0.744] \\
& XGBoost & 0.390 [0.317, 0.471] & 0.503 [0.460, 0.544] & 0.536 [0.512, 0.559] & 0.504 [0.487, 0.519] & 0.494 [0.471, 0.519] & 0.496 [0.467, 0.524] & 0.521 [0.506, 0.537] & 0.511 [0.422, 0.596] & 0.531 [0.459, 0.598] \\
& MLP & 0.512 [0.426, 0.613] & 0.531 [0.490, 0.570] & 0.515 [0.492, 0.539] & 0.509 [0.493, 0.525] & 0.506 [0.484, 0.528] & 0.497 [0.469, 0.526] & 0.519 [0.503, 0.534] & 0.504 [0.417, 0.591] & 0.565 [0.499, 0.638] \\
& Linear & 0.506 [0.424, 0.583] & 0.566 [0.522, 0.606] & 0.540 [0.516, 0.564] & 0.503 [0.488, 0.517] & 0.483 [0.459, 0.506] & \textbf{0.515} [0.485, 0.541] & 0.523 [0.508, 0.538] & 0.569 [0.479, 0.664] & 0.595 [0.517, 0.665] \\
& Linear ($\ell_1$) & 0.500 [0.500, 0.500] & 0.589 [0.548, 0.626] & 0.542 [0.516, 0.566] & 0.509 [0.493, 0.525] & 0.500 [0.500, 0.500] & 0.501 [0.471, 0.528] & 0.521 [0.506, 0.537] & \textbf{0.745} [0.663, 0.827] & \textbf{0.702} [0.635, 0.769] \\

\midrule

\multirow{8}{*}{\rotatebox{90}{\textbf{I$\rightarrow$P}}}
& \textbf{PM1} & \textbf{0.693} [0.546, 0.825] & \textbf{0.743} [0.672, 0.804] & 0.712 [0.659, 0.764] & \textbf{0.822} [0.793, 0.850] & \textbf{0.672} [0.609, 0.731] & 0.532 [0.461, 0.599] & \textbf{0.610} [0.572, 0.650] & \textbf{0.774} [0.623, 0.920] & \textbf{0.693} [0.417, 0.926] \\
& MedGemma 1.5~\citep{sellergren2026medgemma} & 0.562 [0.384, 0.703] & 0.699 [0.598, 0.801] & 0.522 [0.464, 0.589] & 0.556 [0.520, 0.592] & 0.470 [0.398, 0.541] & 0.507 [0.431, 0.583] & 0.498 [0.451, 0.542] & 0.399 [0.270, 0.520] & 0.381 [0.205, 0.615] \\
& XGBoost & 0.464 [0.429, 0.540] & 0.531 [0.493, 0.563] & 0.520 [0.488, 0.551] & 0.527 [0.507, 0.547] & 0.521 [0.487, 0.550] & 0.474 [0.427, 0.515] & 0.505 [0.478, 0.532] & 0.566 [0.561, 0.571] & 0.488 [0.289, 0.568] \\
& MLP & 0.496 [0.424, 0.530] & 0.525 [0.490, 0.555] & 0.543 [0.511, 0.577] & 0.545 [0.526, 0.564] & 0.535 [0.503, 0.569] & 0.461 [0.414, 0.505] & 0.511 [0.481, 0.537] & 0.484 [0.478, 0.488] & 0.468 [0.255, 0.555] \\
& CNN & 0.533 [0.391, 0.674] & 0.537 [0.462, 0.618] &\textbf{0.740} [0.688, 0.796] & 0.755 [0.722, 0.786] & 0.515 [0.452, 0.581] & \textbf{0.546} [0.476, 0.618] & 0.580 [0.536, 0.624] & 0.306 [0.196, 0.417] & 0.498 [0.224, 0.805] \\
& Linear & 0.528 [0.496, 0.593] & 0.525 [0.490, 0.561] & 0.562 [0.532, 0.594] & 0.552 [0.533, 0.571] & 0.504 [0.469, 0.537] & 0.480 [0.436, 0.519] & 0.493 [0.465, 0.520] & 0.532 [0.527, 0.538] & 0.600 [0.519, 0.756] \\
& Linear ($\ell_1$) & 0.466 [0.403, 0.497] & 0.533 [0.494, 0.568] & 0.548 [0.515, 0.580] & 0.546 [0.526, 0.564] & 0.533 [0.498, 0.568] & 0.481 [0.434, 0.525] & 0.514 [0.487, 0.542] & 0.567 [0.562, 0.573] & 0.492 [0.339, 0.571] \\

\midrule

\multirow{6}{*}{\rotatebox{90}{\textbf{G+I$\rightarrow$P}}}
& \textbf{PM1} & \textbf{0.698} [0.571, 0.825] & \textbf{0.749} [0.683, 0.806] & \textbf{0.721} [0.665, 0.775] & \textbf{0.824} [0.797, 0.849] & \textbf{0.691} [0.630, 0.751] & 0.529 [0.455, 0.601] & \textbf{0.629} [0.588, 0.668] & \textbf{0.762} [0.620, 0.900] & \textbf{0.608} [0.389, 0.772] \\
& ContIG~\citep{taleb2022contig} & 0.529 [0.409, 0.654] & 0.618 [0.537, 0.690] & 0.582 [0.531, 0.634] & 0.609 [0.576, 0.640] & 0.582 [0.509, 0.658] & \textbf{0.572} [0.512, 0.636] & 0.579 [0.533, 0.623] & 0.510 [0.179, 0.840] & 0.564 [0.317, 0.816] \\
& XGBoost & 0.523 [0.397, 0.649] & 0.463 [0.379, 0.550] & 0.510 [0.459, 0.564] & 0.559 [0.528, 0.589] & 0.472 [0.413, 0.536] & 0.485 [0.419, 0.552] & 0.528 [0.477, 0.569] & 0.691 [0.531, 0.848] & 0.543 [0.290, 0.778] \\
& MLP & 0.488 [0.371, 0.607] & 0.546 [0.462, 0.633] & 0.538 [0.485, 0.594] & 0.553 [0.522, 0.585] & 0.518 [0.442, 0.588] & 0.481 [0.400, 0.560] & 0.529 [0.482, 0.575] & 0.465 [0.430, 0.499] & 0.296 [0.141, 0.496] \\
& Linear & 0.520 [0.413, 0.628] & 0.481 [0.405, 0.556] & 0.533 [0.479, 0.592] & 0.554 [0.520, 0.587] & 0.447 [0.377, 0.512] & 0.500 [0.432, 0.572] & 0.502 [0.453, 0.547] & 0.451 [0.319, 0.584] & 0.470 [0.342, 0.658] \\
& Linear ($\ell_1$) & 0.512 [0.393, 0.635] & 0.487 [0.407, 0.561] & 0.563 [0.512, 0.615] & 0.553 [0.519, 0.586] & 0.512 [0.438, 0.588] & 0.501 [0.428, 0.574] & 0.540 [0.489, 0.586] & 0.671 [0.633, 0.721] & 0.512 [0.253, 0.768]  \\

\midrule

\multirow{6}{*}{\rotatebox{90}{\textbf{P+G$\rightarrow$P}}}
& \textbf{PM1} & \textbf{0.906} [0.876, 0.933] & \textbf{0.974} [0.965, 0.982] & \textbf{0.878} [0.862, 0.893] & \textbf{0.836} [0.824, 0.847] & \textbf{0.956} [0.949, 0.962] & \textbf{0.859} [0.840, 0.876] & \textbf{0.899} [0.890, 0.909] & \textbf{0.857} [0.800, 0.908] & \textbf{0.852} [0.807, 0.892] \\
& XGBoost & 0.650 [0.589, 0.714] & 0.961 [0.950, 0.971] & 0.797 [0.774, 0.817] & 0.750 [0.734, 0.764] & 0.895 [0.882, 0.909] & 0.789 [0.768, 0.811] & 0.841 [0.831, 0.852] & 0.649 [0.559, 0.736] & 0.734 [0.679, 0.786] \\
& MLP & 0.642 [0.549, 0.736] & 0.961 [0.949, 0.971] & 0.741 [0.718, 0.762] & 0.677 [0.661, 0.692] & 0.892 [0.879, 0.907] & 0.737 [0.711, 0.765] & 0.821 [0.810, 0.833] & 0.668 [0.580, 0.748] & 0.739 [0.676, 0.801] \\
& Linear & 0.705 [0.622, 0.781] & 0.965 [0.957, 0.973] & 0.742 [0.720, 0.762] & 0.668 [0.654, 0.682] & 0.903 [0.890, 0.916] & 0.761 [0.735, 0.785] & 0.815 [0.804, 0.826] & 0.731 [0.636, 0.827] & 0.764 [0.697, 0.826] \\
& Linear ($\ell_1$) & 0.820 [0.761, 0.875] & 0.971 [0.965, 0.977] & 0.804 [0.786, 0.824] & 0.711 [0.698, 0.725] & 0.921 [0.911, 0.932] & 0.787 [0.764, 0.810] & 0.821 [0.810, 0.832] & 0.854 [0.796, 0.910] & 0.841 [0.788, 0.886] \\

\midrule

\multirow{7}{*}{\rotatebox{90}{\textbf{I+P$\rightarrow$P}}}
& \textbf{PM1} & \textbf{0.840} [0.766, 0.912] & \textbf{0.969} [0.945, 0.987] & \textbf{0.797} [0.749, 0.839] & \textbf{0.870} [0.847, 0.890] & \textbf{0.952} [0.924, 0.973] & \textbf{0.861} [0.810, 0.906] & \textbf{0.903} [0.881, 0.926] & \textbf{0.953} [0.906, 0.996] & \textbf{0.911} [0.827, 0.993] \\
& MedGemma 1.5 \citep{sellergren2026medgemma} & 0.687 [0.552, 0.812] & 0.560 [0.463, 0.661] & 0.604 [0.550, 0.658] & 0.560 [0.525, 0.595] & 0.553 [0.474, 0.626] & 0.438 [0.367, 0.507] & 0.512 [0.465, 0.560] & 0.443 [0.262, 0.604] & 0.522 [0.402, 0.611] \\
& XGBoost & 0.700 [0.560, 0.812] & 0.928 [0.882, 0.964] & 0.593 [0.537, 0.651] & 0.630 [0.598, 0.661] & 0.880 [0.831, 0.924] & 0.740 [0.676, 0.802] & 0.807 [0.770, 0.845] & 0.707 [0.494, 0.915] & 0.449 [0.311, 0.591] \\
& MLP & 0.695 [0.556, 0.834] & 0.945 [0.896, 0.979] & 0.698 [0.647, 0.744] & 0.673 [0.643, 0.701] & 0.895 [0.855, 0.932] & 0.709 [0.636, 0.774] & 0.779 [0.739, 0.820] & 0.823 [0.793, 0.852] & 0.659 [0.249, 0.958] \\
& Linear & 0.798 [0.675, 0.888] & 0.941 [0.891, 0.971] & 0.737 [0.693, 0.784] & 0.670 [0.637, 0.700] & 0.887 [0.837, 0.930] & 0.722 [0.651, 0.783] & 0.768 [0.724, 0.807] & 0.903 [0.807, 0.994] & 0.898 [0.771, 0.975] \\
& Linear ($\ell_1$) & 0.732 [0.553, 0.877] & 0.952 [0.908, 0.981] & 0.763 [0.719, 0.806] & 0.687 [0.654, 0.718] & 0.919 [0.877, 0.953] & 0.703 [0.632, 0.768] & 0.793 [0.754, 0.828] & 0.859 [0.711, 0.999] & 0.742 [0.546, 0.912] \\

\midrule

\multirow{6}{*}{\rotatebox{90}{\textbf{P+G+I$\rightarrow$P}}}
& \textbf{PM1} & \textbf{0.841} [0.740, 0.925] & \textbf{0.965} [0.942, 0.983] & \textbf{0.825} [0.782, 0.864] & \textbf{0.865} [0.843, 0.887] & \textbf{0.947} [0.914, 0.972] & \textbf{0.857} [0.802, 0.901] & \textbf{0.892} [0.864, 0.916] & \textbf{0.938} [0.870, 1.000] & \textbf{0.885} [0.787, 0.967] \\
& XGBoost & 0.538 [0.400, 0.659] & 0.846 [0.790, 0.889] & 0.554 [0.501, 0.603] & 0.613 [0.581, 0.647] & 0.792 [0.737, 0.841] & 0.605 [0.534, 0.672] & 0.736 [0.697, 0.774] & 0.713 [0.599, 0.825] & 0.506 [0.234, 0.742] \\
& MLP & 0.557 [0.410, 0.700] & 0.861 [0.801, 0.905] & 0.584 [0.528, 0.634] & 0.608 [0.576, 0.642] & 0.815 [0.761, 0.862] & 0.580 [0.496, 0.657] & 0.705 [0.657, 0.748] & 0.378 [0.365, 0.392] & 0.354 [0.171, 0.495] \\
& Linear & 0.597 [0.474, 0.718] & 0.886 [0.830, 0.927] & 0.613 [0.560, 0.664] & 0.616 [0.585, 0.648] & 0.812 [0.753, 0.868] & 0.624 [0.554, 0.691] & 0.704 [0.660, 0.745] & 0.613 [0.364, 0.859] & 0.601 [0.428, 0.781] \\
& Linear ($\ell_1$) & 0.660 [0.512, 0.789] & 0.931 [0.877, 0.961] & 0.749 [0.705, 0.790] & 0.679 [0.650, 0.710] & 0.907 [0.861, 0.946] & 0.698 [0.626, 0.760] & 0.785 [0.745, 0.820] & 0.935 [0.863, 1.000] & 0.632 [0.400, 0.843] \\

\bottomrule
\end{tabular}
}
\caption{\textbf{Phenotype prediction AUROC comparison against baselines}. Best value for each phenotype within a modality combination is shown in bold.}
\label{suptab:pheno_preds}
\end{sidewaystable}

\section{Experiment details}

\subsection{Loss ablations}\label{supp:ablations}

We ablate two components of PM1's pre-training objective. First, we compare three alternative CL losses: (1) no CL loss (only MLM); (2) standard sigmoid contrastive loss; and (3) our missingness-invariant contrastive objective. We follow SigLIP's ~\citep{sigLIP} implementation for the standard sigmoid contrastive loss but extend it to our multimodal setting by averaging the loss over all permutations of available modality pairs. Second, we compare computing the reconstruction loss only on masked tokens with computing it over all tokens, using our missingness-invariant contrastive objective in both settings. We evaluate the CL losses on both the learned \texttt{[CLS]} embeddings and cross-modal predictions, whereas the reconstruction variants are compared on cross-modal predictions only.

\subsubsection{\texttt{[CLS]} embeddings}\label{supp:cls_emb}

We started by training PM1 until convergence for all three CL objectives described above. We then ran inference on a random subset of 50{,}000 samples and visualized each model's \texttt{[CLS]} embeddings using UMAP with default parameters (Figure~\ref{fig:cl_in_latent}). To complement the qualitative UMAP analysis, we assessed whether the learned \texttt{[CLS]} representations encode glaucoma-related information beyond demographic covariates. Glaucoma status was residualized against covariates, including age and sex, and separate linear probes were fitted to predict the residualized target from \texttt{[CLS]} embeddings. Probe performance was evaluated using mean absolute error (MAE) on the held-out test set. The proposed objective achieved an MAE of 0.376, compared with 0.397 for traditional contrastive learning and 0.433 without contrastive learning, corresponding to relative improvements of 5.3\% and 13.2\%, respectively.

\subsubsection{Cross-modal predictions}\label{supp:pred_ablations}

We evaluated cross-modal reconstruction directly from ablated pretrained checkpoints, without downstream fine-tuning. For each target modality $C$, we provided every nonempty combination of the other two modalities, $A$ and $B$, yielding three predictive settings ($A \rightarrow C$, $B \rightarrow C$, and $A+B \rightarrow C$) for each modality. We ran inference for each setting on the test set and averaged performance across the three input combinations for each target modality. We evaluated genotype predictions using class-balanced accuracy, image predictions using SSIM, and phenotype predictions using AUROC averaged across the nine target phenotypes.

First, we compared contrastive objectives while fixing the MLM objective. Compared with no contrastive learning, our missingness-invariant objective improves class-balanced genotype accuracy by 70.83\%, image structural similarity index measure (SSIM) by 11.38\%, and phenotype AUC by 3.5\%. Compared with SigLIP~\cite{sigLIP}, genotype accuracy remains comparable (-0.002\% class-balanced genotype accuracy), while image SSIM and phenotype AUC improve by 24.4\% and 2.6\%, respectively. Second, we compared reconstruction loss on masked targets with reconstruction over all tokens. Restricting reconstruction loss to masked targets improves class-balanced genotype accuracy by 4.61\%, image SSIM by 29.63\%, and phenotype AUC by 9\%.

\subsection{Gene ontology analysis}
For gene and pathway clusters, we performed enrichment analysis using \texttt{gProfiler}~\citep{gProfiler}. Gene symbols were standardized by removing missing entries, converting names to uppercase, and dropping duplicates. For gene-level enrichment, the set of genes contained in each cluster was used as the query. For pathway-level enrichment, each Reactome/KEGG/WikiPathways pathway was mapped to its annotated member genes, and enrichment was performed on the corresponding gene set. Input pathways were removed from the results.

Enrichment was tested across GO biological process, molecular function, cellular component, Reactome, KEGG, and WikiPathways annotations. When a background gene set was available, enrichment was computed relative to the complete set of genes used for training PM1. Multiple testing was accounted for using the default \texttt{gProfiler} correction procedure, which adjusts for the number and structure of tested functional terms across the selected annotation sources.

\subsection{Cluster analysis}\label{supsec:cluster}
To investigate whether the learned latent representations capture biologically meaningful structure, we examine low-dimensional projections of test-set pathway embeddings~\citep{UMAP}. As shown in Figure \ref{fig:geno_enc_bmarks}b, the encoder organizes selected pathways into three distinct clusters (i–iii) corresponding to related retinal and systemic disease phenotypes. This suggests that the model learns shared biological programs that generalize across diseases and group pathways according to common underlying mechanisms. Cluster i encompasses 12 pathways, all significantly associated with glaucoma and all but one additionally associated with heart attack cases. Gene ontology analysis using \texttt{gProfiler}~\citep{gProfiler} reveals a significant association ($p=5.5\times 10^{-38}$) for pathway R-HSA-202733, involving cell surface interactions at the vascular wall, including the gene \textit{CAV1}. \textit{CAV1} is a known risk factor for primary open-angle glaucoma~\citep{Thorleifsson2010} and has also been implicated in cardiac hypertrophy and heart failure~\citep{Cohen2003}. Cluster ii, comprising 17 pathways (16 linked to dementia and 9 to Alzheimer’s disease), is significantly enriched for the neurotrophin signaling pathway KEGG:04722 ($p = 1.4 \times 10^{-4}$), consistent with evidence that dysregulated neurotrophin–PI3K/Akt signaling contributes to synaptic dysfunction and neurodegeneration in AD~\citep{Razani2021}. Finally, cluster iii encompasses 13 pathways, all significantly associated with diabetic eye disease, of which nine are additionally linked to dementia and Alzheimer’s disease. The cluster is strongly enriched for the glucose metabolism pathway R-HSA-70326 ($p = 3.52 \times 10^{-23}$), consistent with the central role of metabolic dysregulation in both diabetic retinal pathology and neurodegeneration~\citep{Butterfield2019}.

\subsection{Sparse feature analysis}
\label{app:sae}

\paragraph{Models and sparse autoencoders.}
We analyze two target-specific fine-tunes of PM1: macular degeneration and diabetic eye disease.

For each of the 32 fusion blocks, one SAE was trained on the 256-dimensional \texttt{[CLS]} output of training-split participants. It consists of a linear encoder, a ReLU, hard TopK retaining 128 of 2,048 latents~\cite{gao2025scaling}, and a linear decoder with unit-norm columns. We minimized the reconstruction mean squared error with Adam \cite{kingma2014adam} (learning rate $10^{-3}$, batch size 8,192) for 8 epochs. At the layers of the analyzed features, the dictionaries explain 98\% of the variance of validation \texttt{[CLS]} states. Layers are indexed from zero, and a feature index identifies a direction only within its layer's dictionary.

\paragraph{Feature selection.}
Features were selected on the 4,603 validation participants with genotype, phenotype and image data. For feature activation $z$ and modality $m \in \{G, I, P\}$, let
\begin{equation*}
  D_m = \frac{1}{n}\sum_{i=1}^{n} \frac{\bigl|z_i^{(\mathrm{all})} - z_i^{(\mathrm{all}\setminus m)}\bigr|}{\mathrm{SD}\bigl(z^{(\mathrm{all})}\bigr)},
  \qquad J = \min\bigl(D_G, \max(D_I, D_P)\bigr),
\end{equation*}

where modality $m$ is removed with PM1's missing-modality masks and $\mathrm{SD}(z^{(\mathrm{all})})$ is the standard deviation of the feature's activation over the validation participants, which we use as the unit for all feature changes. A feature was eligible if it was nonzero in at least 25 participants, had activation SD above $10^{-6}$, correlated with the output of the fine-tuned phenotype head at $|r| \geq 0.20$, and had $J \geq 0.10$. Of 65,536 features per model, 129 were eligible for AMD and 409 for DR.  Eligible features were ranked by $|r|$, and Section~\ref{sec:mechint} describes the top-ranked feature of each model. Thresholds and ranking were fixed before any pathway or phenotype annotations were inspected.

\paragraph{Genotype-token attribution.}
For participant $i$ with feature activation $z_i$ and token embedding $\mathbf{x}_i$, the attribution of the token is computed via  gradient$\times$input~\cite{shrikumar2017learning}. We average it over the test participants and report each token's share of the total over all 298 tokens (a uniform share is 0.34\%).  Figure~\ref{fig:mechint}b shows, for each feature, the two highest-ranked tokens with more than three retained genes.

\paragraph{Genotype-token perturbations.}
Each of the four tokens in Figure~\ref{fig:mechint}b was compared with two pre-specified control tokens, chosen as the nearest in retained-gene count and in the norm of the token's validation-mean embedding, excluding the tested tokens and any token with Jaccard gene overlap $\geq 0.25$. Matching on gene count ensures that controls summarize a similar number of genes and the norm serves as a heuristic proxy for the typical magnitude of the token's embedding vectors. Both quantities were log-transformed, so that relative rather than absolute differences count, and standardized, so that neither dominates the matching distance. Controls were chosen from these token properties alone, without using attributions, disease labels or any measured change in the feature. Each tested and control token was replaced, in all 4,685 test participants, by its mean embedding over the validation participants, and the outcome is the mean absolute change in the feature's activation, in validation SD (Table~\ref{tab:sae_perturb}). Masking the token as missing with PM1's native mask instead of mean replacement also gave ratios above 1 for all four tokens (1.5--3.1).
A ratio above 1 means that replacing the token moved the feature more than replacing comparable tokens did, and an excess interval above zero means this difference is not explained by bootstrap variability. All four tokens exceeded their controls.

\begin{table}[h]
  \vspace{-2mm}
  \centering
  \small
  \caption{\textbf{Genotype-token perturbations.} Each token in Figure~\ref{fig:mechint}b was replaced by its validation mean in the 4,685 test participants. Token: resulting mean absolute change in the feature ($\times 10^{-3}$ validation SD). Controls: the same change averaged over its two matched control tokens. Ratio: Token / Controls. Excess: Token $-$ Controls, with paired bootstrap 95\% interval.}
  \label{tab:sae_perturb}
  \begin{tabular}{llcccc}
    \toprule
    Feature & Token (retained genes) & Token & Controls & Ratio & Excess [95\% CI] \\
    \midrule
    L24 F686 & IFN-$\gamma$ signaling (94)            & 2.46 & 0.58 & 4.2 & 1.88 [1.76, 2.01] \\
    L24 F686 & Signaling by nuclear receptors (227)   & 0.52 & 0.34 & 1.5 & 0.18 [0.17, 0.20] \\
    L19 F644 & SMAD2/3:SMAD4 (36)                     & 8.31 & 0.91 & 9.1 & 7.40 [6.40, 8.55] \\
    L19 F644 & Signaling by TGF-$\beta$ (92)          & 5.77 & 1.01 & 5.7 & 4.75 [4.06, 5.55] \\
    \bottomrule
  \end{tabular}
  \vspace{-2mm}
\end{table}

\paragraph{Image-token attribution.}
PM1 receives 16 image tokens per eye on a $4 \times 4$ grid. Image-token attribution uses the same gradient$\times$input magnitude as for genotype tokens, averaged over the test participants and normalized over the 32 tokens of both eyes. The central four tokens of each eye receive 39\% of the attribution for L24~F686 (Figure~\ref{fig:mechint}c).

\subsection{Image gradient saliency map}
\label{app:saliency}
Figure~\ref{fig:mechint}e shows the left eye of an EyePACS sample~\cite{eyepacs}, with diabetic retinopathy in both eyes. Attributions were computed with Integrated Gradients~\cite{sundararajan2017axiomatic}, using a Gaussian-blurred copy of the image ($\sigma = 6$ pixels) as the baseline~\cite{sturmfels2020visualizing}. Unlike the common all-black baseline, which assigns near-zero attribution to dark pixels such as vessels and the image background, a blurred baseline removes fine retinal detail while preserving overall color and illumination, so the attribution reflects local structures. For display, signed attributions were summed over color channels, and their absolute values were divided by the 99th percentile and clipped to $[0, 1]$. The map is shown beside the photograph rather than blended with it, and its colors mark attribution only.

\begin{figure}[h]
  \centering
  \includegraphics[width=0.2\linewidth]{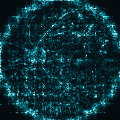}
  \caption{\textbf{Patch-grid structure is present before PM1 fusion.} 
  Attribution map for the photograph in Figure~\ref{fig:mechint}e computed with
  the unmodified RETFound encoder \citep{retfound}.}
  \label{fig:retfound_control}
\end{figure}

The attribution map in Figure~\ref{fig:mechint}e shows a regular grid structure. To test whether this structure arises from PM1, we computed Integrated Gradients maps with the same settings for the unmodified RETFound encoder. We see that the same grid pattern was already present in it before PM1 fusion and aligns with the $14 \times 14$ grid of $16 \times 16$-pixel ViT patches (Figure~\ref{fig:retfound_control}), consistent with patch artifacts reported for ViT attribution maps~\cite{wrobel2026dave}.

\subsection{GWAS image experiment}\label{appendix:gwas}
We performed GWAS using PLINK 2 \citep{plink2} by treating principal components of learned embeddings as quantitative phenotypes. For each model, we extracted one embedding per individual (keeping a single image per IID) and projected embeddings to $10$ PCs via PCA; each PC was tested with linear regression using covariates sex, age, and the first $15$ genotype PCs. To reduce sensitivity to scale/outliers, we optionally residualized each embedding PC on covariates and applied an inverse normal (rank-based) transform prior to association testing.

To summarize the association signal across embedding dimensions, we aggregated per-variant p-values across the $10$ embedding PCs using a conservative Bonferroni-style summary $P=\min(10\cdot \min_i P_{\text{PC}i}, 1)$. For locus discovery and reporting, we performed LD-based clumping with PLINK1 using p-value thresholds $p_1=5\times 10^{-8}$ and $p_2=10^{-7}$, $r^2=0.1$, and a $150$ kb window, using UKB genotype data as the LD reference.


\end{document}